\pdfoutput=1
\documentclass[twocolumn,10pt]{jmlr}

\mlhtrack{findings}

\jmlrproceedings{}{Findings paper presented at the Machine Learning for Health (ML4H) Symposium 2026 (non-archival)}

\hypersetup{pdftitle={Mind the Gap: A Diagnostic Study of Hybrid ICD Coding}, pdfauthor={Zhisheng Sa, Leibo Liu, Sanja Lujic, Louisa Jorm, Oscar Perez-Concha}}

\usepackage{booktabs}
\usepackage{multirow}
\usepackage{tikz}
\usetikzlibrary{arrows.meta, positioning, fit, backgrounds}

\title[Mind the Gap]{Mind the Gap: A Diagnostic Study of Hybrid ICD Coding}

\author{%
 \Name{Zhisheng Sa\nametag{\thanks{Corresponding author.}}} \Email{z.sa@unsw.edu.au}\\
 \Name{Leibo Liu} \Email{leibo.liu@unsw.edu.au}\\
 \Name{Sanja Lujic} \Email{s.lujic@unsw.edu.au}\\
 \Name{Louisa Jorm} \Email{l.jorm@unsw.edu.au}\\
 \Name{Oscar Perez-Concha} \Email{o.perezconcha@unsw.edu.au}\\
 \addr Centre for Big Data Research in Health, University of New South Wales, NSW, Australia
}

\begin{document}

\maketitle

\begin{abstract}
Automated International Classification of Diseases (ICD) coding balances precision on common codes with coverage of rare and unseen codes. Supervised discriminative classifiers perform well on frequent codes but cannot predict codes outside their training set, whereas large language model (LLM) pipelines can retrieve from a broader codebook but are more expensive and less precise on common codes. We investigate whether a hybrid system resolves this trade-off. We build a two-stage hybrid and use it as a diagnostic instrument to find where the pipeline fails, and why. Oracle ablations on MIMIC-III and MIMIC-IV identify the LLM band verifier as the main bottleneck. Across prompts, the precision of accepted band codes stays at $0.22$ to $0.25$ on MIMIC-III, near the $0.19$ base rate: prompts shift the trade-off between false accepts and false rejects without improving separation. Ten prompt variants and a six-fold larger verifier do not fix it in our tests, and retrieval upgrades address a different failure mode. The hybrid trades micro-F1 for long-tail recovery at a cost of about five erroneous codes per correct recovery. Codes outside the classifier's training set become reachable through retrieval, but not accurate: out-of-distribution F1 stays far below deployment grade ($0.085$ and $0.049$ micro-F1 on MIMIC-III and MIMIC-IV respectively). Overall, the results support a discriminative-first deployment strategy: use per-class thresholds for common codes, apply targeted fixes to tail-specific components, and retain a human coder in the loop.
\end{abstract}


\paragraph*{Data and Code Availability}
This study uses the MIMIC-III \citep{johnson2016mimiciii} and MIMIC-IV \citep{johnson2023mimiciv} discharge-summary corpora under the splits of \citet{edin_2023_coding}, and the MDACE evidence-span annotations \citep{cheng_2023_mdace}. All three are de-identified and available to credentialed researchers under the PhysioNet data-use agreement; we accessed them exclusively through PhysioNet under current credentials and CITI training. Code, prompts, Pydantic schemas, retrieval-index build scripts, and the DVC pipeline are released at \url{https://github.com/Sandy-Sa/hybrid-gap}.

\paragraph*{Institutional Review Board (IRB)}
The study was reviewed and approved by the UNSW Human Research Ethics Committee (iRECS7894). The approval covers secondary use of the MIMIC corpora for model development.

\section{Introduction}
\label{sec:intro}

Automated assignment of International Classification of Diseases (ICD) codes to clinical notes is critical for cost reimbursement, epidemiological surveillance, and healthcare resource planning \citep{dong_2022_what_why_where}. Yet it remains one of the most difficult real-world text classification problems. Given a free-text discharge summary, the task is to predict the set of standardised codes a trained human coder would assign for billing and surveillance.\footnote{In routine practice, coders consult the full medical record; following the standard MIMIC benchmarks, we treat the discharge summary as the available note (\S\ref{sec:datasets}).} It is an extreme multi-label task over a label space of tens of thousands of entries. ICD is a family of jurisdictional variants, e.g., ICD-10-CM (US), ICD-10-AM (Australia), ICD-10-CA (Canada), and ICD-10-GM (Germany), each issued in new editions on fixed cycles. ICD-9-CM and ICD-10-CM contain roughly 14{,}000 and 68{,}000 codes respectively \citep{CDC_ICD9CM, NCHS2024ICD10CM}. Code frequency follows a power law, producing a persistent 20- to 30-point gap between micro-F1 and macro-F1 even for state-of-the-art systems \citep{edin_2023_coding}. Micro-F1 weights every code occurrence and so tracks performance on common codes; macro-F1 averages per-code F1 and so tracks coverage of the rare ones.

However, the code that matters for an episode is not necessarily frequent in a corpus. A single missed secondary diagnosis can change a Diagnosis Related Group (DRG) severity tier and the payment for that admission. The codebook also changes over time: ICD-10-CM added between $252$ and $1{,}176$ new codes in each fiscal year from 2023 to 2026 \citep{NCHS2024ICD10CM, CMS2025ICD10Update}, and ICD-10-AM revises on a three-year cycle \citep{IHACPA2025ICD10AM}. Re-training for each revision is costly and needs re-annotated data that is rarely available at release time. A discriminative classifier is bound to its training codeset, so it faces codes it cannot predict, every year, by construction. This study tests codes outside the classifier's label set within one ICD edition; codes added in a later edition are not tested.

Two paradigms dominate current work, with seemingly complementary weaknesses. Discriminative supervised fine-tuning (SFT) classifiers \citep{huang-etal-2022-plm, edin-etal-2024-unsupervised, wu_2025_gom_icd} excel at micro-F1 on frequent codes but collapse on the long tail and cannot emit codes outside their training codeset. Large language model (LLM) agent pipelines, notably Code Like Humans \citep{motzfeldt-etal-2025-code}, reach the full codebook through open-set retrieval and report the strongest rare-code results, but lose head-code precision and cost substantially more at inference. Hybrids that couple the two are increasingly proposed and report incremental gains (\S\ref{sec:related}). What remains unclear is where a strong hybrid still falls short, which component is responsible, and whether a stronger model would fix it.

We build such a hybrid and use it as a diagnostic instrument, not the product (Figure~\ref{fig:pipeline}). \textbf{Stage 1} is a supervised classifier that emits per-code probabilities; high-confidence predictions are accepted, low-confidence predictions are discarded, and a mid-confidence \emph{verification band} between two validation-tuned thresholds is routed onward. \textbf{Stage 2} is an LLM pipeline that verifies the routed codes against the note and retrieves additional codes from the live codebook (\S\ref{sec:method}). We then replay the pipeline's saved decisions with each LLM stage replaced by a ground-truth oracle, measuring the headroom every stage leaves (\S\ref{sec:results:oracle}).

\paragraph{Contributions.}
\textbf{First, failure-mode attribution via oracle ablation.} Three failure modes bound hybrid performance: band verification (the LLM wrongly accepting mid-confidence classifier predictions), gap-fill flooding (retrieval adding many low-precision candidate codes), and not-retrieved codes (gold codes whose code, or a hierarchy prefix of it, never enters the candidate set; the rule cannot separate extraction misses from retrieval misses). Band verification is the main bottleneck. Prompts and model scale move its operating point without improving separation; separation is weaker on MIMIC-III than on MDACE, for reasons we cannot isolate (\S\ref{sec:discussion:verifier}).

\textbf{Second, evidence for a discriminative-first position.} The hybrid matches the macro-optimal SFT classifier on seen codes and buys long-tail recovery at about five erroneous codes per correct recovery. Per-class thresholds recover head-code macro-F1 at zero LLM cost. For deployment, our measurements favour a discriminative classifier plus targeted component fixes over a general agentic loop (\S\ref{sec:discussion}).

\textbf{Third, OOD reachability.} Because retrieval queries the live codebook, out-of-distribution (OOD) codes, meaning codes outside the classifier's label set, become reachable without retraining, and the hybrid is the only tested condition with non-zero OOD F1. The OOD set holds rare codes from the same ICD edition, not codes added in a later edition. Absolute OOD accuracy stays far below deployment grade. The property established is reachability, not accuracy.

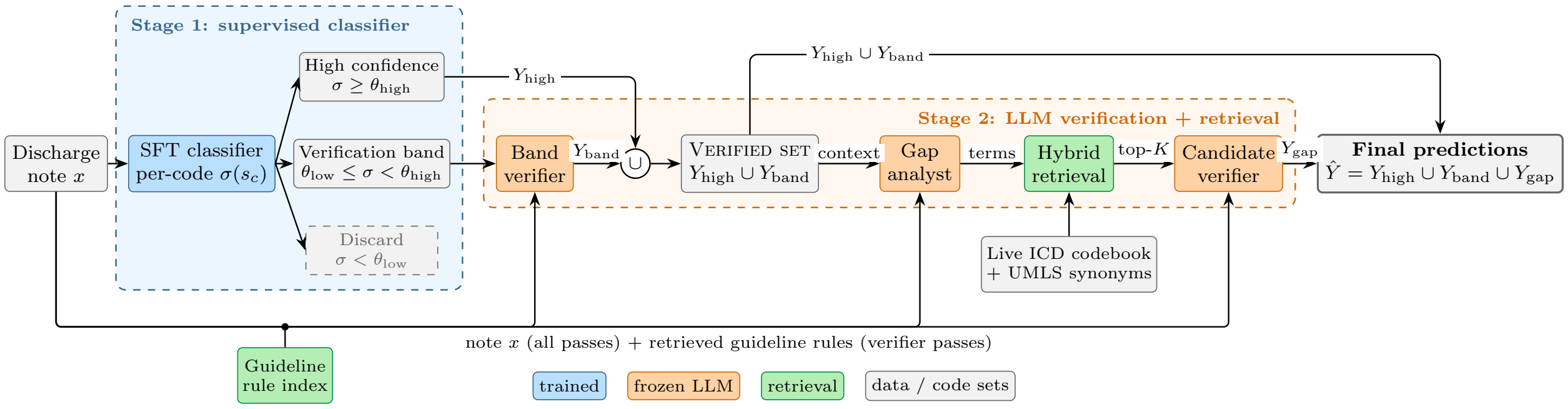
\begin{figure*}[t]
\floatconts{fig:pipeline}{\caption{The two-stage hybrid pipeline. Stage 1 (blue) partitions the classifier posteriors $\sigma(s_c)$ by two validation-tuned thresholds: high-confidence codes are accepted ($Y_\text{high}$), the mid-confidence band goes to the LLM band verifier ($Y_\text{band}$), and the rest are discarded. Stage 2 (orange) extracts documented-but-uncoded terms given the \textsc{verified set}, retrieves top-$K$ candidates per term from the live codebook, and verifies them ($Y_\text{gap}$); the final prediction is $\hat{Y} = Y_\text{high} \cup Y_\text{band} \cup Y_\text{gap}$. Every LLM pass receives the note; the two verifier passes also receive per-call retrieved coding-guideline rules (bottom bus; \S\ref{sec:method-llm}). Blue = trained on task data; orange = frozen LLM passes; green = retrieval over live indices; grey = data and code sets.}}{%
\resizebox{\textwidth}{!}{%
\begin{tikzpicture}[font=\footnotesize, >={Stealth[length=2mm]},
  box/.style={draw, rounded corners=2pt, align=center, inner sep=3pt, minimum height=8mm},
  trained/.style={box, fill=SteelBlue1!45, draw=SteelBlue4},
  llm/.style={box, fill=DarkOrange1!35, draw=DarkOrange3},
  ret/.style={box, fill=DarkSeaGreen2, draw=SpringGreen4},
  data/.style={box, fill=black!5, draw=black!60},
  part/.style={data, font=\scriptsize, inner sep=2pt, minimum width=19mm, minimum height=7mm},
  merge/.style={draw, circle, semithick, fill=white, inner sep=0pt, minimum size=4.2mm},
  lbl/.style={font=\scriptsize, fill=white, inner sep=1.5pt, align=center},
  arr/.style={->, semithick},
  legsw/.style={minimum height=4mm, minimum width=0pt, inner sep=2.5pt, font=\scriptsize},
  stagelbl/.style={font=\bfseries\scriptsize}]

\node[data]    (note) at (0,0)        {Discharge\\note $x$};
\node[trained] (sft)  at (2.1,0)      {SFT classifier\\per-code $\sigma(s_c)$};
\node[part]    (hc)   at (4.55,1.25)  {High confidence\\$\sigma\ge\theta_\text{high}$};
\node[part]    (band) at (4.55,0)     {Verification band\\$\theta_\text{low}\le\sigma<\theta_\text{high}$};
\node[part, dashed, text=black!60] (disc) at (4.55,-1.25) {Discard\\$\sigma<\theta_\text{low}$};
\node[llm]     (bv)   at (6.9,0)      {Band\\verifier};
\node[merge]   (mrg)  at (8.35,0)     {$\cup$};
\node[data]    (vset) at (10.0,0)     {\textsc{Verified set}\\$Y_\text{high}\cup Y_\text{band}$};
\node[llm]     (gap)  at (12.45,0)    {Gap\\analyst};
\node[ret]     (retr) at (14.6,0)     {Hybrid\\retrieval};
\node[llm]     (cv)   at (16.9,0)     {Candidate\\verifier};
\node[data, thick] (fin) at (19.95,0) {\textbf{Final predictions}\\$\hat{Y} = Y_\text{high}\cup Y_\text{band}\cup Y_\text{gap}$};

\node[data, font=\scriptsize, inner sep=2pt] (book)  at (14.6,-1.45) {Live ICD codebook\\+ UMLS synonyms};
\node[ret,  font=\scriptsize, inner sep=2pt] (rules) at (3.3,-3.05)  {Guideline\\rule index};

\coordinate (s1top) at ([yshift=0.45cm]hc.north);
\coordinate (s2top) at ([yshift=0.30cm]vset.north);
\begin{scope}[on background layer]
\node[draw=SteelBlue4, dashed, semithick, fill=SteelBlue1!12, rounded corners=4pt,
      inner xsep=5pt, inner ysep=6pt, fit=(sft)(hc)(band)(disc)(s1top)] (s1box) {};
\node[draw=DarkOrange3, dashed, semithick, fill=DarkOrange1!6, rounded corners=4pt,
      inner xsep=5pt, inner ysep=6pt, fit=(bv)(mrg)(vset)(gap)(retr)(cv)(s2top)] (s2box) {};
\end{scope}
\node[stagelbl, text=SteelBlue4,  anchor=north west]
      at ([xshift=3pt,yshift=-2pt]s1box.north west) {Stage 1: supervised classifier};
\node[stagelbl, text=DarkOrange3, anchor=north east]
      at ([xshift=-3pt,yshift=-2pt]s2box.north east) {Stage 2: LLM verification + retrieval};

\draw[arr] (note) -- (sft);
\draw[arr] (sft.east) -- (hc.west);
\draw[arr] (sft.east) -- (band.west);
\draw[arr] (sft.east) -- (disc.west);
\draw[arr] (band) -- (bv);
\draw[arr] (bv) -- node[lbl, above=0.5pt] {$Y_\text{band}$} (mrg);
\draw[arr, rounded corners=3pt] (hc.east) -| (mrg.north);
\node[lbl] at (6.9,1.25) {$Y_\text{high}$};
\draw[arr] (mrg) -- (vset);
\draw[arr] (vset) -- node[lbl, above=0.5pt] {context} (gap);
\draw[arr] (gap) -- node[lbl, above=0.5pt] {terms} (retr);
\draw[arr] (retr) -- node[lbl, above=0.5pt] {top-$K$} (cv);
\draw[arr] (cv) -- node[lbl, above=0.5pt] {$Y_\text{gap}$} (fin);
\coordinate (railtop) at ([yshift=1.15cm]vset.north);
\draw[arr, rounded corners=3pt] (vset.north) -- (railtop) -| (fin.north);
\node[lbl] at ([xshift=1.7cm]railtop) {$Y_\text{high}\cup Y_\text{band}$};

\draw[arr] (book) -- (retr);
\draw[arr, rounded corners=2pt] (note.south) -- (0,-2.35) -| (bv.south);
\draw[arr, rounded corners=2pt] (note.south) -- (0,-2.35) -| (gap.south);
\draw[arr, rounded corners=2pt] (note.south) -- (0,-2.35) -| (cv.south);
\draw[semithick] (rules.north) -- (3.3,-2.35);
\fill (3.3,-2.35) circle (1.5pt);
\node[lbl, below=1.5pt] at (9.7,-2.35) {note $x$ (all passes) + retrieved guideline rules (verifier passes)};

\node[trained, legsw] (leg1) at (7.4,-3.2) {trained};
\node[llm,  legsw, right=3mm of leg1] (leg2) {frozen LLM};
\node[ret,  legsw, right=3mm of leg2] (leg3) {retrieval};
\node[data, legsw, right=3mm of leg3] (leg4) {data / code sets};
\end{tikzpicture}}}
\end{figure*}

\section{Related Work}
\label{sec:related}

\paragraph{Discriminative models.}
Deep learning approaches to automated ICD coding have progressed from convolutional architectures \citep{mullenbach-etal-2018-explainable, li_yu_2020}, through graph- and hierarchy-aware methods \citep{cao-etal-2020-hypercore}, to transformer encoders with label-wise attention \citep{vu_2020_laat, huang-etal-2022-plm, yuan-etal-2022-code} and hierarchical extreme multi-label extensions \citep{liu_2022_hila, liu_2023_xrlat}, and most recently to label--text cross-attention over pre-trained backbones (PLM-CA, CoRelation) \citep{edin-etal-2024-unsupervised, luo-etal-2024-corelation}. We adopt the cleaned MIMIC splits of \citet{edin_2023_coding} throughout (\S\ref{sec:datasets}). On those splits, \citet{wu_2025_gom_icd} (\textbf{GoM-ICD}) achieve state-of-the-art discriminative micro-F1 ($0.620$ on MIMIC-III-CLEAN) via a bidirectional long short-term memory (BiLSTM) mixture-of-experts architecture.

\paragraph{LLM agent pipelines.}
Direct prompting of LLMs for ICD coding consistently underperforms discriminative baselines \citep{falis2024autonomous, soroush_2024_llm}, motivating a shift to agentic decompositions that mirror how professional coders work. \citet{motzfeldt-etal-2025-code} (CLH) implement an Analyze--Locate--Assign--Verify workflow over the full $\sim$70K ICD-10-CM codes, reporting higher macro-F1 than PLM-ICD on the MDACE benchmark but lower micro-F1. 
\citet{li_2025_multi_agent} (MAC) and \citet{li_2024_multi_agents_icd} adopt similar multi-agent decompositions with role-specialised prompts.

\paragraph{Hybrid approaches.}
Hybrid approaches combine discriminative classifiers with LLM components at inference in two patterns. \emph{LLM-first} systems have an LLM generate candidates that a discriminative verifier scores~\citep{yang_2023_hybrid, li_2025_multi_agent}; both inherit the verifier's fixed label space lock-in, leaving codes outside its label set unrecoverable. \emph{Retrieve-then-rerank} systems apply BM25 or dense retrieval over the full label space followed by an LLM or cross-encoder reranker \citep{wang-etal-2024-multi, kwan_2024_llm_coders, baksi-etal-2025-medcoder}; they open the label space but lack a per-instance prior, bounding reranker precision by first-stage recall, and recent biomedical evidence shows LLM rerankers can degrade retrieval without joint retriever--reranker alignment \citep{rivera_2025_rag_degrade, sander_2025_rag_degrade}. The closest prior work is \citet{akkhawatthanakun2026agentic}, who have an agentic LLM audit accept or reject PLM-ICD candidates on the same $19{,}801$-note MIMIC-IV test split and also conclude that LLMs work better as verifiers than as generators; they report precision only. We extend this line with a stage-wise evaluation and failure attribution under micro- and macro-F1. Our pipeline is of this hybrid kind rather than fully agentic: it has a fixed stage order, a deterministic classifier gate, and a frozen LLM, with no tool-use loop.

\paragraph{Generalisation to rare and unseen codes.}
A parallel line of work targets generalisation beyond the training distribution: zero- and few-shot reformulations \citep{rios-kavuluru-2018-shot, song_2021_generalization, yang_2023_multi_few_shot}, hierarchical curriculum learning \citep{ren_2022_hicu}, and knowledge-graph-augmented classifiers \citep{yang-etal-2022-knowledge-injected, zhang-etal-2025-general}.
\citet{yuan-etal-2022-code} (MSMN) ground code representations in UMLS synonyms because code expressions in clinical text differ from their ICD descriptions; our search-miss analysis points in the same direction, although it cannot separate extraction misses from retrieval misses ($70.6\%$ of false-negative gold codes are not retrieved, \S\ref{sec:results:errors}). \citet{yang-etal-2022-knowledge-injected} (KEPTLongformer) rerank the top-300 candidates produced by MSMN, so the reachable label space is still set by the first-stage model. \citet{zhang_2026_code_centric} fine-tune smaller LLMs with span-level supervision, and \citet{motzfeldt-etal-2025-code} reach the full $\sim$70K ICD-10-CM space via open-set retrieval, with the strongest rare-code performance to date. Across these approaches, \emph{improvements on the tail typically trade off against micro-F1 on the head}.

\section{Method}
\label{sec:method}

\subsection{Stage 1: SFT Discriminative Model}
\label{sec:method-sft}

We predict a code set $\hat{Y} \subseteq \mathcal{L}$ for note $x$, where $\mathcal{L}$ is the ICD code space.

We pair a Qwen3 backbone with a per-label cross-attention head over the backbone hidden states, following PLM-CA \citep{edin-etal-2024-unsupervised}; per-code probabilities $\sigma(s_c)$ are obtained by a sigmoid over the resulting logits (architecture and training recipe in Appendix~\ref{app:setup}). We train with binary cross-entropy using LoRA adapters \citep{hu_2022_lora} and an AdamW/OneCycle recipe. We adopt \textbf{Qwen3-4B-Base} after a sweep over $\{0.6, 1.7, 4, 8\}$B base and instruction-tuned variants (Appendix~\ref{app:scaling}).

\paragraph{Operating points.}
Stage~1 outputs per-code posteriors $\sigma(s_c)$. Both decision thresholds for Stage~2 are read off the SFT validation curve as the macro-F1- and micro-F1-optimal operating points: $\theta_\text{low}=\tau^\star_\text{macro}$ and $\theta_\text{high}=\tau^\star_\text{micro}$. The interval $[\tau^\star_\text{macro}, \tau^\star_\text{micro}]$ is the region of SFT scores on which the macro-F1- and micro-F1-optimal decisions disagree \citep{lipton2014thresholding}; we route exactly this region to the LLM verifier (Appendix~\ref{app:setup}). Codes above the band are accepted directly ($Y_\text{high}$) and codes below it are discarded.

\subsection{Stage 2: LLM Pipeline}
\label{sec:method-llm}

All Stage-2 LLM passes share a single frozen open-weights backbone (GPT-OSS-20B in our main experiments; see \S\ref{sec:impl} for the full configuration and Appendix~\ref{app:llm-scale} for cross-scale comparisons). Outputs use JSON-schema constrained decoding (schemas in Appendix~\ref{app:prompts}) and every evidence quote is checked post hoc against the source note. The check is not enforced: a quote that fails is flagged or blanked and the decision is kept (rates in Appendix~\ref{app:limitations}).

\paragraph{Guideline grounding.}
The two verifier passes are grounded in the official ICD-9-CM, ICD-10-CM, and ICD-10-PCS (Procedure Coding System) coding manuals: relevant rules are retrieved per call from a pre-built rule index. The gap analyst instead carries fixed code-system rule fragments in its prompt (Appendix~\ref{app:prompts}).

\paragraph{Band verification.}
\label{sec:band-verification}
The band verifier receives the note together with chunked $\langle\text{code}, \text{description}\rangle$ pairs from the verification band (\S\ref{sec:method-sft}) and returns a \textsc{Confirmed}/\textsc{Rule out} decision per code, each with an evidence or contradiction quote requested verbatim (schema and decision rules in Appendix~\ref{app:prompts}). The union of the high-confidence tier and the band-verified codes forms the \textsc{verified set} consumed by the remainder of the pipeline.

\paragraph{Gap analysis.}
\label{sec:gap-analysis}
A single LLM call per note runs a ``gap analyst'' task: given the note and the \textsc{verified set} rendered as code and description pairs, it returns diagnoses and procedures documented in the note but not covered (Appendix~\ref{app:prompts}). Each item must carry a verbatim quote, which is then checked against the note and flagged if it does not match; flagged items are retained. Because the verified set has already been confirmed in \S\ref{sec:band-verification}, the gap-analysis prompt presents it as fixed context rather than as candidates for review.

\paragraph{Hybrid candidate retrieval.}
Each extracted diagnosis or procedure term is normalised and expanded into ICD candidates by fusing, via Reciprocal Rank Fusion, a dense BioLORD-2023-C bi-encoder and a BM25 lexical index over code descriptions plus their Unified Medical Language System (UMLS) \texttt{MRCONSO} synonym pool. We keep the top $K{=}5$ fused candidates per term subject to a minimum-score threshold (floor); full retrieval recipe (pooling, stemming, RRF~$k$, source-abbreviation filters) is in Appendix~\ref{app:retrieval}.

\paragraph{Candidate verification.}
The top-$K$ candidate codes for each term are verified under a \emph{mutual-exclusivity} instruction: at most one candidate per term may be confirmed, since the retrieved list represents competing codes for the same extracted concept. The LLM receives the note, the extracted term, and the candidate list with retrieval scores and guideline hints, and returns a verdict per candidate under the schema of \S\ref{sec:band-verification}. Codes marked \texttt{Confirmed} are added to the predicted set; rejected candidates and terms with no passing candidate are dropped.

The evaluation protocol, including the \textsc{InDist} vs.\ \textsc{OOD} decomposition, is presented in \S\ref{sec:experiments}.

\section{Experimental Setup}
\label{sec:experiments}

\subsection{Datasets}
\label{sec:datasets}

We use three datasets (Table~\ref{tab:datasets}). MIMIC-III-CLEAN and MIMIC-IV train the Stage~1 SFT classifier and evaluate the full system; all splits follow \citet{edin_2023_coding} where applicable.

\paragraph{MIMIC-III-CLEAN}
Discharge summaries from MIMIC-III, using the cleaning and admission-level split. We keep only codes that appear at least ten times across the train, validation and test splits together. We also drop the $21$ admissions that overlap with the MDACE prompt-development set. This reduces the test set from $8{,}734$ to $8{,}713$ admissions across Tables~\ref{tab:main}--\ref{tab:stages}.

\paragraph{MIMIC-IV}
Discharge summaries with the ICD-10 split. The code space is larger and more granular than MIMIC-III-CLEAN (Table~\ref{tab:datasets}).

\paragraph{MDACE (prompt development and error analysis only).}
\citet{cheng_2023_mdace}'s coder-grade ICD-9 corpus with explicit evidence spans. We use it only to develop the Stage~2 prompts and settings (Appendix~\ref{app:ablations}) and, after evaluation, for the error analyses of \S\ref{sec:results:errors}. The prompt sweep (Appendix~\ref{app:variants}), the backbone comparison (Appendix~\ref{app:llm-scale}) and the error analyses (\S\ref{sec:results:errors}, Appendix~\ref{app:ablations}) are therefore development-set diagnostics. The headline results in Tables~\ref{tab:main}--\ref{tab:stages} use MIMIC test splits never seen during prompt development. The prompt-development subset is restricted to admissions that do not appear in the MIMIC-III-CLEAN training set.

\paragraph{InDist versus OOD.}
We evaluate each test set under three label-space conditions: \textsc{InDist}, restricted to codes in the SFT classifier's label set; \textsc{OOD}, restricted to gold codes outside that label set; and \textsc{Full}, their union (sizes in Table~\ref{tab:datasets}). A discriminative-only classifier cannot predict any \textsc{OOD} code by construction, so its \textsc{Full} score is capped by its \textsc{InDist} score. The hybrid is designed to break this ceiling.

\begin{table}[t]
\floatconts{tab:datasets}{\caption{Datasets: split sizes (admissions), label-space sizes $|C|$ (the micro-F1 label space), and macro-F1 denominators $N_\text{eval}$ (codes with at least one test positive; \S\ref{sec:metrics}). \textsc{InDist} is the classifier label set~\citep{edin_2023_coding}; \textsc{OOD} is gold codes outside that set; \textsc{Full} is their union. MDACE ($89$ admissions not seen by Stage~1) is used only for Stage-2 prompt development and post-hoc error analysis.}}{%
  \small
  \setlength{\tabcolsep}{3pt}
  \begin{tabular}{lrrr}
    \toprule
    & MIMIC-III & MIMIC-IV & MDACE \\
    \midrule
    \multicolumn{4}{l}{\emph{Admissions}} \\
    Train / Val & $38{,}401$ / $5{,}577$ & $89{,}102$ / $13{,}378$ & $89$ \\
    Test & $8{,}713$ & $19{,}801$ & --- \\
    \midrule
    \multicolumn{4}{l}{\emph{Codes: $|C|$ ($N_\text{eval}$)}} \\
    \textsc{InDist} & $3{,}681$ ($3{,}681$) & $7{,}942$ ($7{,}935$) & $411$ \\
    \textsc{OOD} & $5{,}248$ ($1{,}896$) & $18{,}251$ ($5{,}972$) & --- \\
    \textsc{Full} & $8{,}929$ ($5{,}577$) & $26{,}193$ ($13{,}907$) & --- \\
    \bottomrule
  \end{tabular}
  }
\end{table}

\subsection{Evaluation Protocol}
\label{sec:metrics}

We report micro- and macro-F1 using the corrected formulation of \citet{edin_2023_coding} (mean of per-label F1 rather than F1 of averaged precision and recall), which roughly doubles macro scores relative to the older convention. Macro-F1 is averaged over the codes with at least one positive instance in the test split ($N_\text{eval}$, Table~\ref{tab:datasets}), since per-code F1 is undefined at zero test support. Micro-F1 is computed over the full prediction label space ($|C|$), so spurious predictions on zero-support codes still penalise precision. We report both metrics for the \textsc{InDist}, \textsc{OOD}, and \textsc{Full} scopes, plus the mean number of predicted codes per note as a calibration check. All comparisons are at the admission level on the same splits; numbers from prior work are re-evaluated unless measured under this protocol. Precision/recall decompositions and ranking metrics are in Appendix~\ref{app:cost}.

\subsection{Baselines and Ablations}
\label{sec:baselines}

We anchor against published discriminative classifiers (PLM-ICD~\citep{huang-etal-2022-plm}, PLM-CA~\citep{edin-etal-2024-unsupervised}, GoM-ICD~\citep{wu_2025_gom_icd}); non-comparable cells are marked ``--''. Internally, the SFT classifier is reported at two operating points, $\tau^\star_\text{macro}$ (macro-optimal) and $\tau^\star_\text{micro}$ (micro-optimal, also the band's upper edge $\theta_\text{high}$), both derived from its validation curve \citep{lipton2014thresholding}. We use the same SFT classifier across every hybrid condition so that gains are attributable to Stage~2.

\subsection{Implementation Details}
\label{sec:impl}

\paragraph{Stage 1.}
We train one classifier checkpoint per dataset (ICD-9 on MIMIC-III-CLEAN, ICD-10 on MIMIC-IV) and reuse it across every hybrid condition. Inputs are left-truncated to $4096$ tokens, the knee of the length--performance curve (Appendix~\ref{app:scaling}, Table~\ref{tab:seq-len}). Full training recipe in Appendix~\ref{app:setup}.

\paragraph{Stage 2.}
The frozen backbone introduced in \S\ref{sec:method-llm} is GPT-OSS-20B; generation and constrained-decoding hyperparameters are in Appendix~\ref{app:hyperparams}, and cross-scale comparisons on MDACE are in Appendix~\ref{app:llm-scale}. Retrieval uses RRF with $k{=}60$ over BioLORD-2023-C~\citep{remy_2024_biolord} and \texttt{bm25s}; full configuration in Appendix~\ref{app:retrieval}. For the band-verifier diagnostic of \S\ref{sec:discussion:verifier} we run an additional 10-variant prompt sweep on MDACE (development set; Appendix~\ref{app:variants}). Gap-analyst prompts were refined with an LLM agent on the development split (Appendix~\ref{app:ablations}; disclosure in Appendix~\ref{app:ethics}).

\paragraph{Cost and latency.}
Stage-2 inference adds roughly $30$--$50{\times}$ wall-clock over SFT-only (${\approx}1.6$--$1.7$\,s/note vs ${\approx}31$--$56$\,ms). Full cost breakdowns are in Appendix~\ref{app:hyperparams} (Table~\ref{tab:cost-matched}).

\section{Results}
\label{sec:results}

\subsection{Main Results}
\label{sec:results:main}

The hybrid matches the macro-optimal classifier on seen codes and is the only condition with non-zero OOD F1, at a cost in micro-F1. Table~\ref{tab:main} reports all conditions on the three label sets of Table~\ref{tab:datasets}.

\begin{table*}[t]
\floatconts{tab:main}{\caption{Main results; all values are F1. $95\%$ bootstrap CIs and precision/recall decompositions are in Appendix~\ref{app:cost}, Table~\ref{tab:pr-decomp-prf}; headline contrasts pass paired bootstrap $p{<}0.001$. Operating points as defined in \S\ref{sec:baselines}. $^\dagger$on MIMIC-III-CLEAN (same vocabulary as ours). $^\ddagger$on MIMIC-III full~\citep{mullenbach-etal-2018-explainable}: shared vocabulary, different test split, so the comparison is indicative. $^\S$corrected arithmetic-mean macro-F1 of~\citet{edin_2023_coding}, not the harmonic-mean formulation of~\citet{huang-etal-2022-plm}.}}{%
\footnotesize
\setlength{\tabcolsep}{3pt}
\begin{tabular}{llcccccc}
\toprule
& & \multicolumn{2}{c}{\textsc{InDist}} & \multicolumn{2}{c}{\textsc{OOD}} & \multicolumn{2}{c}{\textsc{Full}} \\
\cmidrule(lr){3-4} \cmidrule(lr){5-6} \cmidrule(lr){7-8}
Dataset & Method & micro & macro & micro & macro & micro & macro \\
\midrule
\multirow{9}{*}{MIMIC-III}
  & PLM-ICD~\citep{edin_2023_coding}       & 0.596$^\dagger$ & 0.266$^\dagger$ & --- & --- & 0.589$^\ddagger$ & 0.228\textsuperscript{\ddag\,\S} \\
  & PLM-CA~\citep{edin-etal-2024-unsupervised}    & ---   & ---   & --- & --- & 0.600$^\ddagger$ & 0.247$^\ddagger$ \\
  & GoM-ICD~\citep{wu_2025_gom_icd}                          & \textbf{0.620}$^\dagger$ & ---   & --- & --- & \textbf{0.617}$^\ddagger$ & --- \\
\cmidrule(l){2-8}
  & SFT only ($\tau{=}\tau^\star_\text{macro}{=}0.125$) & $0.556$ & \textbf{0.332} & --- & --- & $0.552$ & $0.219$ \\
  & SFT only ($\tau{=}\tau^\star_\text{micro}{=}0.311$) & $0.613$ & $0.295$ & --- & --- & $0.607$ & $0.195$ \\
  & \textbf{Hybrid (ours)} & $0.551$ & $0.331$ & \textbf{0.085} & \textbf{0.112} & $0.540$ & \textbf{0.257} \\
\midrule
\multirow{6}{*}{MIMIC-IV (ICD-10)}
  & PLM-ICD~\citep{edin_2023_coding}                 & 0.585 & 0.211 & --- & --- & ---  & ---  \\
  & GoM-ICD~\citep{wu_2025_gom_icd}                          & \textbf{0.613} & ---   & --- & --- & ---  & ---  \\
\cmidrule(l){2-8}
  & SFT only ($\tau{=}\tau^\star_\text{macro}{=}0.123$) & $0.539$ & \textbf{0.306} & --- & --- & $0.534$ & $0.174$ \\
  & SFT only ($\tau{=}\tau^\star_\text{micro}{=}0.362$) & $0.610$ & $0.268$ & --- & --- & \textbf{0.602} & $0.153$ \\
  & \textbf{Hybrid (ours)} & $0.555$ & $0.302$ & \textbf{0.049} & \textbf{0.035} & $0.545$ & \textbf{0.187} \\
\bottomrule
\end{tabular}}
\end{table*}

On \textsc{InDist} macro-F1 the hybrid matches the macro-optimal SFT (Table~\ref{tab:main}; $0.331$ vs $0.332$, paired bootstrap $|\Delta|{<}0.001$, $p{=}0.59$). It is the only tested condition with non-zero F1 on OOD codes. The combined effect is a $+0.038$ \textsc{Full} macro-F1 lift ($95\%$ CI $[+0.034, +0.042]$, paired bootstrap $p{<}0.001$) at a $1.2$-point \textsc{Full} micro-F1 cost. We attribute the macro gain to long-tail recovery (\S\ref{sec:results:where:freq}) and the micro loss to the band verifier rather than the pipeline design (\S\ref{sec:results:oracle}).

Our SFT alone at its macro-optimal threshold ($0.125$) already exceeds the PLM-ICD reproduction of \citet{edin_2023_coding} on \textsc{InDist} macro-F1, so the hybrid's gains layer on a competitive classifier rather than complement a weak one. The classifier's own precision-recall trade-off is reported as a threshold sweep on the band's upper endpoint (Table~\ref{tab:band-width}), a per-class threshold pilot (Table~\ref{tab:per-class-thresholds}), precision and recall decompositions (Table~\ref{tab:pr-decomp-prf}) and ranking metrics (Table~\ref{tab:pr-decomp-topk}).

\subsection{Oracle Ablation: Where the Bottleneck Lives}
\label{sec:results:oracle}

Replacing the band verifier with a perfect one gives the largest micro-F1 gain in the ablation, but that gain is an upper bound, not a closable amount. Table~\ref{tab:oracle} reports a sequential oracle ablation. Starting from the SFT-only baselines, it adds band verification and then gap-fill, replacing each LLM component with an oracle where indicated. Both oracles use the same rule: accept a candidate iff it is in the gold set. Oracle gap-fill is bounded by the $K{=}5$ retrieved candidates per term, so it gives an upper bound on verification headroom with retrieval held fixed, not the absolute ceiling of the gap branch; it is not the closable gain. Because the band is $[\tau^\star_\text{macro}, \tau^\star_\text{micro})$, the two SFT-only rows are also the band baselines: \textsc{sft\_macro} accepts every band code and \textsc{sft\_micro} rejects every band code.

\begin{table}[t]
\floatconts{tab:oracle}{\caption{Oracle waterfall on \textsc{Full} (micro-F1), anchored at \textsc{sft\_micro} ({=}\textsc{sft\_high}). The band is $[\tau^\star_\text{macro}, \tau^\star_\text{micro})$, so \textsc{sft\_macro} is the accept-all band baseline and \textsc{sft\_micro} ({=}\textsc{sft\_high}) is the reject-all band baseline. \textsc{+real\_bv} / \textsc{+oracle\_bv}: real or oracle band verifier. \textsc{+real\_gf}: real gap-fill on top of \textsc{+real\_bv} (the full pipeline); \textsc{+oracle\_gf}: oracle gap-fill on top of \textsc{+oracle\_bv}, bounded by $K{=}5$ retrieval. Oracle deltas are upper bounds, not closable gains. Point estimates without CIs.}}{%
\footnotesize
\setlength{\tabcolsep}{4pt}
\resizebox{\columnwidth}{!}{%
\begin{tabular}{lcc}
\toprule
Configuration                  & MIMIC-III & MIMIC-IV \\
\midrule
\textsc{sft\_macro}: accepts every band code & 0.552 & 0.534 \\
\textsc{sft\_high}: rejects every band code  & 0.607 & 0.602 \\
\midrule
\textsc{+real\_bv}             & 0.581 & 0.571 \\
\textsc{+oracle\_bv}           & \textbf{0.697} & \textbf{0.705} \\
\addlinespace
\textsc{+real\_gf}             & 0.540 & 0.545 \\
\textsc{+oracle\_gf}           & \textbf{0.715} & \textbf{0.716} \\
\bottomrule
\end{tabular}}}
\end{table}

Replacing the real band verifier with the oracle adds $+0.116$ micro-F1 on MIMIC-III and $+0.134$ on MIMIC-IV, larger than every other delta. Adding oracle gap-fill on top adds a further $+0.018$ and $+0.011$. Two caveats apply. First, the two oracle deltas start from different baselines: the band-verifier delta is measured against the real verifier, while oracle gap-fill is added on top of an already-oracle band verifier, so the order favours the band verifier. Second, the oracle gain grows with band width, because a wider band gives a perfect verifier more to fix. The band is read off the validation curve, not tuned, so the claim is limited to this principled band (sweep in Table~\ref{tab:band-width}). The real verifier sits between the two band baselines on micro-F1 ($0.581$, against $0.552$ for accept-all and $0.607$ for reject-all on MIMIC-III) and roughly matches accept-all on macro-F1 ($0.222$ against $0.219$; Tables~\ref{tab:main} and~\ref{tab:stages}). \emph{Within these limits, the band verifier is the bottleneck on hybrid micro-F1; retrieval and selection are secondary.}

Per-code attribution gives an order-free check that points the same way. For every code the pipeline adds relative to the reject-all baseline (\textsc{sft\_high}), we label it a recovery if it is in the gold set and an error otherwise. On MIMIC-III, band-verifier decisions account for $55\%$ of the false positives the pipeline adds ($39{,}542$ of $72{,}539$) and $82\%$ of its recoveries ($11{,}451$ of $13{,}902$); on MIMIC-IV, $58\%$ and $89\%$ (Appendix~\ref{app:delta-attribution}, Table~\ref{tab:delta}). The combined error-to-recovery ratio is $5.22{:}1$ on MIMIC-III and $5.59{:}1$ on MIMIC-IV, stable within $\pm 0.4$ despite the roughly threefold code-space gap. Prompts shift the in-band false-accept and false-reject rates without improving separation (\S\ref{sec:discussion:verifier}).

\subsection{Stage-Wise Decomposition}
\label{sec:results:stages}

Band verification buys macro-F1 at a small micro cost, and unverified gap-fill is the stage that floods the prediction set. Table~\ref{tab:stages} reports cumulative pipeline outputs after each stage, anchored at the SFT classifier at its micro-optimal threshold (\textsc{sft\_high}, the band's upper edge); the delta columns show each stage's marginal contribution to F1, that is, each row minus the row above it.
The three sequential stages added to \textsc{sft\_high} are \textsc{+band\_verify} (Stage 2.1, LLM verification of predictions inside the band), \textsc{+gap\_fill} (Stage 2.2--2.3, retrieval-based candidate generation for codes not yet predicted), and \textsc{+verify\_gap\_fill} (Stage 2.4, per-(term, code) LLM verification of retrieved candidates).

\begin{table}[t]
\floatconts{tab:stages}{\caption{Stage-wise pipeline decomposition; all values are F1 ($\mu$=micro, $M$=macro). $95\%$ bootstrap CIs are in Appendix~\ref{app:cost}, Table~\ref{tab:pr-decomp-prf}. All stage deltas pass paired-bootstrap $p{<}0.0001$ except \textsc{+gap\_fill}, which is the raw top-5 candidate set before candidate verification.}}{%
\footnotesize
\setlength{\tabcolsep}{3pt}
\begin{tabular}{lcccc}
\toprule
Stage & micro & $\Delta\mu$ & macro & $\Delta M$ \\
\midrule
\multicolumn{5}{l}{\emph{MIMIC-III \textup{\textsc{Full}} ($|C|{=}8{,}929$, $N_\text{eval}{=}5{,}577$)}} \\
\textsc{sft\_high} ($\tau{=}0.311$) & $0.607$ & ---      & $0.195$ & ---      \\
\quad\textsc{+band\_verify}       & $0.581$ & $-0.026$ & $0.222$ & $+0.027$ \\
\quad\textsc{+gap\_fill}          & $0.373$ & $-0.208$ & $0.191$ & $-0.031$ \\
\quad\textsc{+verify\_gap\_fill}  & $0.540$ & $+0.167$ & $0.257$ & $+0.066$ \\
\midrule
\multicolumn{5}{l}{\emph{MIMIC-IV \textup{\textsc{Full}} ($|C|{=}26{,}193$, $N_\text{eval}{=}13{,}907$)}} \\
\textsc{sft\_high} ($\tau{=}0.362$) & $0.602$ & ---      & $0.153$ & ---      \\
\quad\textsc{+band\_verify}       & $0.571$ & $-0.031$ & $0.176$ & $+0.023$ \\
\quad\textsc{+gap\_fill}          & $0.425$ & $-0.146$ & $0.158$ & $-0.018$ \\
\quad\textsc{+verify\_gap\_fill}  & $0.545$ & $+0.120$ & $0.187$ & $+0.029$ \\
\bottomrule
\end{tabular}}
\end{table}

\textsc{band\_verify} improves macro-F1 at a small micro cost: the principled band routes a wider mid-confidence pool than a fixed $0.5$ upper cutoff would (Appendix~\ref{app:ablations}, Table~\ref{tab:band-width}), so a few more borderline false positives pass verification and more long-tail true positives are recovered.
\textsc{gap\_fill} floods the prediction set with low-precision candidates; \textsc{verify\_gap\_fill} recovers most of that loss, leaving a small net micro cost in exchange for a net macro gain.

Stage effects are also chapter-specific and asymmetric across diagnoses and procedures; procedure chapters show much larger gap-fill swings than diagnoses. Per-chapter breakdowns with bootstrap CIs are in Appendix~\ref{app:chapters}.

\subsection{Where Are the Gains, and What Is Missed}
\label{sec:results:errors}

\paragraph{Where are the gains.}
\label{sec:results:where:freq}
The macro gain comes from the long tail, and OOD codes are reached but not coded accurately. Binning codes by training-set occurrence \citep{edin_2023_coding}, the SFT classifier at its micro-optimal threshold shows a roughly threefold head-to-tail code-level micro-F1 drop ($0.71{\to}0.22$, recall $0.74{\to}0.14$). The hybrid roughly doubles tail recall ($0.14{\to}0.28$) and lifts tail-bin macro-F1 from $0.13$ to $0.20$ on Edin's original 1--10 bin (the wider rank-$>$1{,}000 tail of Appendix~\ref{app:chapters} gives $0.23{\to}0.27$). This tail recovery is the source of the macro gain. Only gap-fill reaches the OOD codes, at $0.085$ micro / $0.112$ macro on MIMIC-III and $0.049$ micro / $0.035$ macro on MIMIC-IV. This sits in the same regime as the wider literature: no published system we are aware of reaches deployment-grade F1 on codes it was never trained on. The best dedicated generalised zero-shot system reports $0.209$ micro-F1 on zero-shot codes on MIMIC-III \citep{song_2021_generalization}, under a feature-generation setup not directly comparable to ours (Appendix~\ref{app:comparability}). OOD recovery concentrates in chapters with stable terminology; per-bin and per-chapter breakdowns are in Appendix~\ref{app:chapters}.

\paragraph{Search-miss diagnosis.}
\label{sec:results:errors:grounding}
Most missed gold codes never reach the candidate set. On MDACE's $89$-note span subset (development set), $125/177 = 70.6\%$ of false-negative gold codes are \emph{not retrieved}: neither the code nor a matching hierarchy prefix appears among the retrieved candidates, although the note contains annotated evidence. The rule cannot tell an extraction miss from a retrieval miss. Hierarchy mismatch ($20.3\%$) and ambiguity ($9.0\%$) account for the remainder (Appendix~\ref{app:ablations}, Table~\ref{tab:search-miss}). Evidence-span grounding rates for the same subset are in Appendix~\ref{app:ablations} (Table~\ref{tab:grounding}).

\section{Discussion}
\label{sec:discussion}

\paragraph{What is the bottleneck in hybrid ICD coding?}\label{sec:discussion:verifier}
The dominant bottleneck is band verification. Among the three failure modes, it carries the largest oracle headroom on hybrid micro-F1, an upper bound (Table~\ref{tab:oracle}: $+0.116$ MIMIC-III, $+0.134$ MIMIC-IV; caveats in \S\ref{sec:results:oracle}). Under every prompt tested on MIMIC-III, the precision of accepted band codes stays at $0.22$ to $0.25$ against a $0.19$ base rate (Table~\ref{tab:variants-mimic-iii}): prompts trade false accepts for false rejects without improving separation. The three false-accept rates have disjoint Wilson $95\%$ intervals, while the three precision intervals overlap. The same holds on the MDACE development set: across ten variants the false-accept rate falls from $0.43$ to $0.13$ as the false-reject rate rises from $0.14$ to $0.75$, while precision stays at $0.29$ to $0.36$ against a $0.19$ base rate, and the three replicated variants keep the same order on both corpora (Appendix~\ref{app:variants}, Tables~\ref{tab:variants} and~\ref{tab:variants-mimic-iii}). What differs is the level of separation: for the three replicated variants, accepted codes are enriched over the base rate by a factor of $1.7$ to $1.9$ on MDACE and $1.1$ to $1.3$ on MIMIC-III. The evaluated notes and candidate distributions differ, so we cannot attribute this to gold-standard construction. One hypothesis is that evidence-span gold (MDACE) agrees with an evidence-driven verifier more often than billing-code gold (MIMIC-III) does. Scoring the same verifier decisions against both label sets on the admissions shared by MDACE and MIMIC-III would test this directly. We read the flat precision as pointing to supervision-side interventions rather than prompt-side ones. A learned per-code verification head trained on band-conditioned data would be fitted to each corpus's own labels, with per-class thresholds outside the band as its natural complement (see deployment implications).

\paragraph{Does scale solve the problem?}
Not in our tests. On MDACE (development set) at the principled band, scaling GPT-OSS $6{\times}$ ($20$B$\to$$120$B) yields $+0.016$ micro-F1 but $-0.026$ macro-F1. GPT-OSS-20B remains the best macro-F1 point despite being the smallest backbone tested (Appendix~\ref{app:llm-scale}, Table~\ref{tab:llm-scale}). The comparison is single seed without confidence intervals, the prompts were developed with the 20B model, and only the GPT-OSS family and Qwen3.6 were tested; no stronger open-weights model and no zero-retention hosted model was run: PhysioNet's guidance restricts sending MIMIC text to third-party APIs, so all Stage-2 models were served locally.

\paragraph{What does this say about LLM-augmented coding more broadly?}\label{sec:discussion:gap-fill-flooding}\label{sec:discussion:terminology}
Each failure mode sits in a different part of the pipeline and demands a different intervention. Gap-fill flooding is a \emph{retrieval-side precision} problem: the combined error-to-recovery ratio is nearly identical across MIMIC-III and MIMIC-IV (\S\ref{sec:results:oracle}, Appendix~\ref{app:delta-attribution}), and a skip-band ablation localises OOD coverage to candidate-verify rather than band-verify (Appendix~\ref{app:ablations}, Table~\ref{tab:order-ablation}). Not-retrieved codes are a separate \emph{recall} problem: for $70.6\%$ of MDACE false-negative gold codes, neither the code nor a hierarchy prefix enters the candidate set (\S\ref{sec:results:errors:grounding}). The fix may sit in extraction, retrieval, or both. Band verification, as argued above, is \emph{supervision-side}: a retrieval upgrade does not fix the verifier's separation problem, and a verification head does not improve retrieval recall. On our evidence, progress on LLM-augmented coding is therefore more likely to come from \emph{component-specialised} models than from a stronger general-purpose model in a fully agentic loop \citep{motzfeldt-etal-2025-code}.

\paragraph{Deployment implications.}

The measurements support a discriminative-first deployment. On head codes, the discriminative classifier with per-class thresholds is the right tool: the top-$50$ pilot recovers $+0.047$ top-$50$ macro-F1 at zero LLM cost (Appendix~\ref{app:ablations}, Table~\ref{tab:per-class-thresholds}). Band verification is not deployable as-is: on MIMIC-III its accepted codes are barely enriched over the base rate under any prompt tested (precision $0.22$ to $0.25$ against $0.19$; Table~\ref{tab:variants-mimic-iii}). Gap-fill makes rare codes and codes outside the classifier's label set reachable at about five erroneous codes per correct recovery (Appendix~\ref{app:delta-attribution}). A human coder therefore stays in the loop: the pipeline surfaces candidate codes for review, with a verbatim evidence quote where one passed the substring check, and does not code autonomously. Where this paper reads false positives as codes documented in the note but missing from the billing labels, that reading is a hypothesis: no coder reviewed them.

\paragraph{Limitations.}
Our evaluation rests on MIMIC-derived corpora from a single US academic medical centre; transfer to other hospital systems, jurisdictions, and note types is not validated, and a third corpus with a distinct gold-construction protocol is missing. MDACE is small ($89$ span-annotated admissions), and many OOD tail codes have single-digit test support. Compute constraints precluded multi-seed runs of the full pipeline, so Stage-2 seed variance is not characterised. The within-band false-accept characterisation rests on a $10$-variant MDACE sweep and a $3$-variant MIMIC-III replication; the shared-admission re-scoring described above is the direct test of the corpus hypothesis and was not run. No clinical coder reviewed the false positives. The scale comparison is single seed without confidence intervals, and no stronger verifier was tested. The OOD set contains rare codes from the same ICD edition, not codes added in a later edition; a paired edition swap is future work, and absolute OOD F1 is far below deployment grade. Several Stage-2 design choices (evidence quotes that are checked but not enforced, the mutual-exclusivity constraint, US-only guideline injection, global thresholds) encode assumptions we only partially characterise. Extended limitations are in Appendix~\ref{app:limitations}, and ethical considerations in Appendix~\ref{app:ethics}.

\section{Conclusion}
\label{sec:conclusion}

Our SFT-plus-LLM hybrid matches the macro-optimal SFT classifier on in-distribution codes and is the only tested condition with non-zero OOD F1, at about five erroneous codes per correct recovery and OOD accuracy far below deployment grade. Oracle ablation identifies band verification as the main bottleneck; prompts and scale move its operating point without improving separation, and the weaker separation on MIMIC-III than on MDACE remains unexplained. The productive next interventions are component-specialised and, in our tests, not scale-driven: a learned per-code verification head, extraction and synonym-retrieval fixes for not-retrieved codes, and per-class thresholds outside the band, deployed discriminative-first with a human coder in the loop.

\acks{This research was undertaken with the assistance of resources from the National Computational Infrastructure (NCI Australia), an NCRIS enabled capability supported by the Australian Government; experiments ran on Gadi. Z.S. is supported by an Australian Government Research Training Program (RTP) Scholarship, a UNSW University Postgraduate Award, and a Centre for Big Data Research in Health (CBDRH) PhD top-up scholarship; UNSW and CBDRH also funded this work. We thank PhysioNet and the MIT Laboratory for Computational Physiology for access to MIMIC-III and MIMIC-IV, the US National Library of Medicine for the UMLS licence, and Tim Chard (Macquarie University) for advice on study design and methodology and for reviewing the manuscript.}

\bibliography{mindgap}

\clearpage

\appendix

\section{SFT Discriminative Model: Hyperparameters and Infrastructure}
\label{app:setup}

\paragraph{Head architecture.}
We follow the PLM-CA head of \citet{edin-etal-2024-unsupervised}: given backbone hidden states $H \in \mathbb{R}^{T \times d}$ and learnable per-label queries $Q \in \mathbb{R}^{|\mathcal{L}| \times d}$, we compute $A = \mathrm{softmax}(QK^\top)$, $O = \mathrm{LayerNorm}(AV)$, and per-code logits $s = O\,\mathbf{w}_\text{out} + b_\text{out}$ with $K = HW_k$, $V = HW_v$, $\mathbf{w}_\text{out} \in \mathbb{R}^d$ shared across labels; the softmax scale is fixed to $1$ following \citet{edin-etal-2024-unsupervised}. The block is single-head at full backbone width $d$; $W_k$ has no bias, $W_v$ has a bias; LayerNorm is post-attention. $Q$, $W_k$, $W_v$, $\mathbf{w}_\text{out}$ are initialised from $\mathcal{N}(0, 0.03^2)$ with $W_v$ and output biases zeroed; LoRA adapters use \texttt{peft} defaults.

\paragraph{Preprocessing.}
Discharge summaries are tokenised with the backbone's native tokenizer and left-truncated to $T = 4096$ tokens, preserving the tail of the note where coding-relevant content concentrates. Formatted laboratory result blocks are stripped prior to tokenisation.

\paragraph{Threshold tuning.}
Threshold tuning follows the procedure in \S\ref{sec:method-sft}. For ICD-9 this yields $(\theta_\text{low}, \theta_\text{high})=(0.125, 0.311)$; for ICD-10, $(0.123, 0.362)$. Each optimum is located by a validation sweep at $0.01$ resolution followed by a $0.001$ refinement within $\pm 0.02$ of the coarse optimum. No tuning is performed on the MDACE development split.

\paragraph{Infrastructure.}
Training runs on a $2\times$NVIDIA H200 GPU node with DDP data parallelism, PyTorch~$2.11.0$ (CUDA~$12.9$) and PyTorch Lightning~$2.6.4$. We enable bf16-true mixed precision and TF32 matmul kernels; Lightning's \texttt{deterministic=True} flag is set and all Python, NumPy, PyTorch, and worker RNGs are seeded for reproducibility. No gradient clipping is applied (Lightning default) and gradient checkpointing is disabled; the effective update batch of $64$ is realised as per-device batch $4 \times 2$ GPUs $\times$ $8$ accumulation steps. A full training run completes in approximately $26$ H200 GPU-hours ($\approx 13$~h wall-clock on the two-GPU configuration above).

Table~\ref{tab:sft-hparams} lists the complete hyperparameter configuration.

\begin{table}[t]
\floatconts{tab:sft-hparams}{\caption{Stage 1 training configuration.}}{%
\small
\begin{tabular}{ll}
\toprule
\textbf{Hyperparameter} & \textbf{Value} \\
\midrule
\multicolumn{2}{l}{\emph{Data}} \\
Sequence length $T$ & 4096 \\
Truncation side & left \\
\midrule
\multicolumn{2}{l}{\emph{Optimisation}} \\
Optimiser & AdamW \\
Peak learning rate & $5\times 10^{-4}$ \\
Min learning rate & peak$/(2.5{\times}10^{5})$ \\
Schedule & OneCycleLR, cosine \\
Warm-up fraction & 0.1 \\
$(\beta_1, \beta_2)$ & $(0.9,\, 0.95)$ \\
Weight decay & $10^{-3}$ (on 2D params only) \\
Effective batch size & 64 \\
Max epochs & 15 \\
Early-stopping patience & 3 (val. loss) \\
Precision & BF16 \\
Loss & per-label BCE \\
Head dropout & 0.1 \\
\midrule
\multicolumn{2}{l}{\emph{LoRA}} \\
Rank $r$ & 32 \\
$\alpha$ & 16 \\
Dropout & 0.1 \\
Bias & none \\
Target modules & $\{q,k,v,o,\text{up},\text{down}\}\_\text{proj}$ \\
\midrule
\multicolumn{2}{l}{\emph{Reproducibility}} \\
Random seed & 314 \\
GPUs & $2\times$ NVIDIA H200 \\
Framework & PyTorch Lightning 2.6.4 \\
\bottomrule
\end{tabular}}
\end{table}

\paragraph{Seed policy.}
\texttt{set\_global\_seed(DEFAULT\_SEED)} is invoked at the entry point of every Stage~1 script and every Stage~2 LLM script, seeding Python \texttt{random}, NumPy, PyTorch (CPU + CUDA), the DataLoader worker init, and the vLLM sampler. \texttt{DEFAULT\_SEED}$=314$.

\paragraph{Software versions.}
Stage~1 (training) and Stage~2 (LLM pipeline and retrieval) share a single client-side environment: Python~$3.12.1$, PyTorch~$2.11.0$ (CUDA~$12.9$), PyTorch~Lightning~$2.6.4$, \texttt{transformers}~$5.9.0$, \texttt{peft}~$0.19.1$, \texttt{openai}~$2.37.0$ (Python client to the vLLM OpenAI-compatible endpoint), \texttt{bm25s}~$0.3.9$. The vLLM server runs separately at version~$0.19$. The full pinned dependency graph is released as \texttt{uv.lock}.

\section{SFT Backbone Scaling Sweep on MIMIC-III-CLEAN}
\label{app:scaling}

\begin{table}[t]
\floatconts{tab:sft-miiic}{\caption{Stage-1 SFT results on MIMIC-III-CLEAN (8{,}734 test notes, 3{,}681 codes). LoRA $r=32$, lr $5\times 10^{-4}$, $T=4096$, left-truncation, lab results stripped. GoM-ICD row is \citet{wu_2025_gom_icd}'s reported micro-F1 on the same split for context.}}{%
  \small
  \setlength{\tabcolsep}{3pt}
  \resizebox{\columnwidth}{!}{%
\begin{tabular}{lccc}
    \toprule
    \textbf{Backbone} & \textbf{\#LoRA} & \textbf{$\theta^*_{\text{macro}}$: mi/ma} & \textbf{$\theta^*_{\text{micro}}$: mi/ma} \\
    \midrule
    Qwen3-0.6B & 22.4M & 0.554 / 0.320 & 0.602 / 0.289 \\
    Qwen3-1.7B & 43.5M & \textbf{0.577} / \textbf{0.332} & 0.609 / \textbf{0.307} \\
    \textbf{Qwen3-4B} & 74.4M & 0.556 / \textbf{0.332} & \textbf{0.613} / 0.295 \\
    Qwen3-8B & 117M & 0.508 / 0.312 & 0.601 / 0.272 \\
    \midrule
    GoM-ICD & -- & -- & 0.620 / -- \\
    \bottomrule
  \end{tabular}}
  }
\end{table}

Table~\ref{tab:sft-miiic} reports the sweep. F1 plateaus around the 1.7B--4B range and regresses at 8B; 4B leads on the micro-optimal micro-F1 ($0.613$) and matches 1.7B on the macro-optimal macro-F1 ($0.332$), with 1.7B narrowly leading the other two cells, consistent with the observation of \citet{motzfeldt-etal-2025-code} that scale alone does not cure long-tail memorisation.
We adopt 4B as Stage~1 since the gap to 1.7B at the cells where 1.7B leads is ${\leq}0.021$ while 4B's micro-optimal micro-F1 is the operating point used by the hybrid pipeline.
At identical parameter count \texttt{-Base} variants beat Instruct on macro-F1 at every size we tested.
Our Qwen3-4B-Base SFT reaches micro-F1 $0.613$ on the MIMIC-III-CLEAN test set reported in Table~\ref{tab:main}, within $0.007$ of GoM-ICD's reported 2025 discriminative SOTA on the same split.

\begin{table}[t]
\floatconts{tab:seq-len}{\caption{Effect of input sequence length on Qwen3-4B-Base PLM-CA on MIMIC-III-CLEAN. All runs use left truncation with lab results removed; thresholds tuned for micro-F1.}}{%
\small
\setlength{\tabcolsep}{4pt}
\resizebox{\columnwidth}{!}{%
\begin{tabular}{lcccccc}
\toprule
\multirow{2}{*}{Seq.\ Len.} & \multicolumn{3}{c}{Micro} & \multicolumn{3}{c}{Macro} \\
\cmidrule(lr){2-4} \cmidrule(lr){5-7}
 & P & R & F1 & P & R & F1 \\
\midrule
1024 & 0.511 & 0.460 & 0.484 & 0.245 & 0.193 & 0.193 \\
2048 & 0.584 & 0.535 & 0.559 & 0.294 & 0.257 & 0.250 \\
4096 & 0.635 & 0.592 & 0.613 & 0.345 & 0.298 & 0.296 \\
6144 & \textbf{0.643} & \textbf{0.604} & \textbf{0.623} & \textbf{0.352} & \textbf{0.311} & \textbf{0.307} \\
\bottomrule
\end{tabular}}}
\end{table}

Micro-F1 climbs steeply from 1024 to 4096 tokens (+12.9 points) but plateaus thereafter, with 6144 yielding only a marginal +1.0 point gain over 4096 at roughly twice the compute, suggesting 4096 sits near the knee of the length--performance curve for MIMIC-III discharge summaries.

\section{Example Prompts and Schemas}
\label{app:prompts}

This appendix documents the gap-analyst prompt and the two Pydantic schemas (\texttt{GapAnalysisResult}, \texttt{VerificationResponse}) used for constrained JSON decoding across the Stage-2 LLM pipeline. The full prompt suite for the three Stage-2 sub-stages: gap analyst, band verifier, and top-$N$ verifier, together with the shared coding-guideline fragments injected into them, is released verbatim in the accompanying codebase. Prompt fragments are parameterised by code system; the gap-analyst skeleton below shows the ICD-9-CM injection points used for the MIMIC-III experiments, with ICD-10-CM variants structurally identical. Unicode right-arrows ($\rightarrow$) in the source prompts are rendered as \texttt{->} in the listings.

\subsection*{Gap Analyst}

The system prompt is shown with f-string interpolation points retained as \verb|{...}| markers.

\paragraph{System prompt (structural skeleton).}
The system prompt opens by framing the role (clinical coding gap analyst given a discharge summary and an existing code list) and then walks through the following sections; only the headings are reproduced here, each with a two-sentence summary of intent.

{\footnotesize\begin{verbatim}
CRITICAL GOALS
  Maximise recall of clinically relevant
  diagnoses and procedures documented in the
  note but not already covered by an assigned
  code. Every item must carry auditable
  evidence (exact quoted span + section), use
  the most specific term as written, and pay
  special attention to rare or atypical
  conditions that the upstream classifier
  systematically under-codes.

HOW TO DECIDE "MISSING"
  For each candidate, retain it unless the
  assigned codes already include an exact code
  for the same condition; risk factors and
  upstream conditions are always coded
  separately from their sequelae. Code-system-
  specific combination and etiology/manifestation
  rules are injected by code_type, and when in
  doubt the item is kept for the downstream
  verifier to decide.

WHAT TO SCAN
  Past Medical History / active chronic
  conditions and Social History sections are
  enumerated as required scan targets, including
  named common comorbidities (hypertension,
  diabetes, hyperlipidemia, tobacco use, etc.)
  that must be listed as gaps if not already
  explicitly coded.

INCLUSION RULES
  Code-system-specific diagnoses and procedures
  rule blocks, plus shared DO_NOT_INVENT,
  EVIDENCE_REQUIREMENTS, and DEDUPLICATION
  fragments, are injected here. These constrain
  what counts as an extractable item and forbid
  fabrication of quotes or codes not supported
  by the note.

UNCERTAINTY HANDLING
  Under uncertainty the policy is to favour
  recall and list the item, never to fabricate
  evidence; if an exact substring cannot be
  located, the closest containing phrase is used
  without paraphrasing. The model is instructed
  not to stall or repeat reasoning.

OUTPUT FORMAT (STRICT)
  Return JSON only (no markdown, no commentary)
  with exactly two top-level keys, "diagnoses"
  and "procedures"; empty arrays are returned
  when no gaps are found. Code-system-specific
  normalisation rules and the output schema are
  appended to fix field names and value
  conventions.
\end{verbatim}}

\noindent The full system prompt is released verbatim in the accompanying codebase.

\paragraph{User prompt.}
{\footnotesize\begin{verbatim}
Review the following discharge summary and the
list of ICD codes already assigned.
Identify any diagnoses or procedures documented
in the note that are NOT covered by the
assigned codes.

<ASSIGNED_CODES>
{code_list}
</ASSIGNED_CODES>

<DISCHARGE_SUMMARY>
{note}
</DISCHARGE_SUMMARY>
\end{verbatim}}

\noindent where \verb|{code_list}| is the assigned codes formatted one per line as \texttt{"i. CODE - DESCRIPTION"} and \verb|{note}| is the raw discharge-summary text.

\subsection*{Output Schemas}

Both Stage-2 verifier sub-stages share the \texttt{VerificationResponse} schema; the gap-analyst sub-stage uses \texttt{GapAnalysisResult}.

\paragraph{\texttt{GapAnalysisResult}.}
{\footnotesize\begin{verbatim}
class Evidence(BaseModel):
    quote: str
    section: str

class Diagnosis(BaseModel):
    name: str
    normalized: str
    evidence: list[Evidence]

class Procedure(BaseModel):
    name: str
    normalized: str
    evidence: list[Evidence]

class GapAnalysisResult(BaseModel):
    diagnoses: list[Diagnosis] = \
        Field(default_factory=list)
    procedures: list[Procedure] = \
        Field(default_factory=list)
\end{verbatim}}

\noindent The released schema also has an optional third list, \texttt{specificity\_upgrades}, which later stages do not use.

\paragraph{\texttt{VerificationResponse}.}
Used by both Stage-2 verifier sub-stages (band verifier and top-$N$ verifier); the top-$N$ ``at most one verdict marked Confirmed'' constraint is enforced at the prompt level rather than in the schema.
{\footnotesize\begin{verbatim}
class CodeVerdict(BaseModel):
    code: str
    evidence_quote: str
    contradiction_quote: str | None = None
    decision: str  # "Confirmed" or "Rule out"
    correct: bool | None = None

class VerificationResponse(BaseModel):
    verdicts: list[CodeVerdict]
\end{verbatim}}

\section{Retrieval Recipe}
\label{app:retrieval}

\paragraph{Code corpus.} The retrievable code list is the union of (i) the ICD-9-CM and ICD-9-PCS long titles for ICD-9 runs, or the ICD-10-CM and ICD-10-PCS long titles for ICD-10 runs, and (ii) UMLS \texttt{MRCONSO.RRF} string variants whose source vocabulary tag matches the active code system and whose language tag is \texttt{ENG}. Diagnoses and procedures are indexed separately. For ICD-9, the expanded corpus is $87{,}990$ entries for diagnoses ($14{,}567$ titles plus $73{,}423$ synonyms) and $20{,}963$ entries for procedures ($3{,}882$ titles plus $17{,}081$ synonyms). For ICD-10, the diagnosis corpus is $231{,}737$ entries ($95{,}109$ titles plus $136{,}628$ synonyms); the procedure corpus is $216{,}179$ entries ($81{,}369$ titles plus $134{,}810$ synonyms).

\paragraph{Dense encoder.} Code text and extracted query terms are embedded with \texttt{FremyCompany/BioLORD-2023-C}~\citep{remy_2024_biolord} using CLS pooling over the final hidden states followed by L2 normalisation. 

\paragraph{Lexical index.} BM25 indexing uses the \texttt{bm25s} library with default English tokenisation and Porter2 (Snowball English) stemming applied to both index-time and query-time strings. The lexical index is built once over the same expanded corpus.

\paragraph{Fusion.} Per query term, we run dense top-$20$ and BM25 top-$20$ retrieval independently and combine via Reciprocal Rank Fusion with $k{=}60$:
\[
  \text{RRF}(d) = \sum_{r \in \{r_\text{dense}(d), r_\text{bm25}(d)\}} \frac{1}{k + r}.
\]
We then keep the top $K{=}5$ fused candidates per term subject to $\text{RRF\_score} \geq 0.015$.

\paragraph{Source-abbreviation filters.} \texttt{MRCONSO} rows are first filtered to \texttt{LAT=ENG}, then matched against a per-edition, per-code-type \texttt{SAB} whitelist: $\{\texttt{ICD9CM},\allowbreak \texttt{MTHICD9}\}$ for both ICD-9 diagnoses and procedures, $\{\texttt{ICD10CM}\}$ for ICD-10 diagnoses, and $\{\texttt{ICD10PCS}\}$ for ICD-10 procedures. Each ICD code is joined to its UMLS CUI via this whitelist, after which we additionally pull strings from a fixed cross-ontology set $\{\texttt{SNOMEDCT\_US},\allowbreak \texttt{MSH},\allowbreak \texttt{NCI},\allowbreak \texttt{CSP},\allowbreak \texttt{AOD},\allowbreak \texttt{CHV},\allowbreak \texttt{MEDLINEPLUS},\allowbreak \texttt{NDFRT},\allowbreak \texttt{RXNORM}\}$ for any row sharing the CUI; this CUI-bridged step surfaces clinical and consumer-oriented surface forms that the ICD source vocabularies alone do not contain. Per code we retain at most $10$ synonyms (deduplicated against the long title), giving the corpus sizes reported above. The narrow primary whitelist preserves coding fidelity (no other vocabularies set the canonical code-string mapping); the broader CUI-bridge whitelist captures lexical variation while excluding noisy or non-clinical sources.

\paragraph{Reuse.} Per-term retrieval outputs are written once per run as a pipeline stage output and reused by the candidate-verification and evaluation stages. Dense embeddings and the BM25 index are rebuilt on each retrieval run.

\paragraph{Corpus and model versions.}
UMLS Metathesaurus release \textsc{2025AB} (\texttt{MRCONSO.RRF}); ICD-9-CM / ICD-9-PCS FY\,$2011$ (the last edition prior to the US ICD-10 transition, covering the MIMIC-III discharge window); ICD-10-CM / ICD-10-PCS FY\,$2022$ for MIMIC-IV; \texttt{FremyCompany/BioLORD-2023-C}. 

\section{Stage-2 Hyperparameters}
\label{app:hyperparams}

Stage-1 hyperparameters are listed in Table~\ref{tab:sft-hparams} (Appendix~\ref{app:setup}). Stage-2 defaults are summarised in Table~\ref{tab:stage2-hparams}.

\begin{table}[t]
\floatconts{tab:stage2-hparams}{\caption{Stage-2 default hyperparameters. Sweep ranges and ablations are in Appendix~\ref{app:ablations}.}}{%
\small
\setlength{\tabcolsep}{3pt}
\begin{tabular}{lp{0.53\columnwidth}}
\toprule
\textbf{Hyperparameter} & \textbf{Value} \\
\midrule
\multicolumn{2}{l}{\emph{Band thresholds}} \\
$\theta_\text{low}=\tau^\star_\text{macro}$ & $0.125$ (MIMIC-III) / $0.123$ (MIMIC-IV) \\
$\theta_\text{high}=\tau^\star_\text{micro}$ & $0.311$ (MIMIC-III) / $0.362$ (MIMIC-IV) \\
\midrule
\multicolumn{2}{l}{\emph{LLM serving}} \\
Backbone & GPT-OSS-20B \\
Quantization & MXFP4 (upstream-native) \\
Server & vLLM $0.19$ (OpenAI-compatible) \\
\texttt{reasoning\_effort} & \texttt{low} \\
Concurrency cap & $96$ in-flight \\
JSON-schema decoding & enabled \\
\midrule
\multicolumn{2}{l}{\emph{Sampling}} \\
Temperature & $0.0$ \\
\texttt{top\_p}, \texttt{top\_k} & unset (vLLM defaults) \\
\texttt{max\_tokens} & unset (no output cap) \\
\texttt{repetition\_penalty} & $1.1$ (gap analyst only) \\
Sampling seed & $314$ (bumped on retry) \\
\midrule
\multicolumn{2}{l}{\emph{Band verifier}} \\
\texttt{chunk\_size} & $20$ codes per LLM call \\
\midrule
\multicolumn{2}{l}{\emph{Retrieval}} \\
Dense encoder & BioLORD-2023-C \\
Lexical index & \texttt{bm25s}, Porter2 stem \\
RRF $k$ & $60$ \\
Top-$K$ per term & $5$ \\
$\text{min\_score}$ floor & $0.015$ \\
\midrule
\multicolumn{2}{l}{\emph{Candidate verifier}} \\
\texttt{top\_n} & $5$ \\
Mutual exclusivity & enforced \\
\bottomrule
\end{tabular}}
\end{table}

\begin{table}[t]
\floatconts{tab:stage2-cost}{\caption{Per-note Stage-2 LLM cost by sub-pass, GPT-OSS-20B + vLLM, summed over admissions with at least one Stage-2 call. Inference runs on the full pre-filter set ($8{,}734$ MIMIC-III / $19{,}802$ MIMIC-IV admissions); the metric tables of \S\ref{sec:results} use the MDACE-filtered $8{,}713$-admission subset for MIMIC-III and score $19{,}801$ MIMIC-IV admissions (one has procedure codes only), so $n$ here differs from Table~\ref{tab:datasets} by design. \emph{Calls/note} fractions arise because some admissions have no in-band codes (band verify) or no extracted gap terms (candidate verify). Retrieval (BioLORD-2023-C + \texttt{bm25s} RRF) is parquet-only and not an LLM call. End-to-end wall-clock is $1.6$\,s/note on MIMIC-III, $1.7$\,s/note on MIMIC-IV (single H200, $96$ in-flight requests).}}{%
\footnotesize
\setlength{\tabcolsep}{3pt}
\begin{tabular}{lrrr}
\toprule
Sub-pass & In tok./note & Out tok./note & Calls/note \\
\midrule
\multicolumn{4}{l}{\emph{MIMIC-III \textup{\textsc{Full}} ($n{=}8{,}734$ notes)}} \\
\quad band verify       & $6.4$K  & $742$   & $0.99$ \\
\quad gap analysis      & $5.2$K  & $1{,}012$ & $1.00$ \\
\quad candidate verify  & $40.0$K & $2{,}209$ & $7.50$ \\
\quad \textbf{total}    & \textbf{51.7K} & \textbf{3{,}964} & \textbf{9.49} \\
\midrule
\multicolumn{4}{l}{\emph{MIMIC-IV \textup{\textsc{Full}} ($n{=}19{,}802$ notes)}} \\
\quad band verify       & $7.0$K  & $918$   & $1.00$ \\
\quad gap analysis      & $5.7$K  & $999$   & $1.00$ \\
\quad candidate verify  & $39.1$K & $2{,}160$ & $7.07$ \\
\quad \textbf{total}    & \textbf{51.8K} & \textbf{4{,}076} & \textbf{9.06} \\
\bottomrule
\end{tabular}}
\end{table}

\paragraph{Cost and latency.}
Per-pass breakdown is in Table~\ref{tab:stage2-cost}. Wall-clock cost is as reported in \S\ref{sec:impl}.

\paragraph{Cost-matched stage comparison.}
Table~\ref{tab:cost-matched} recomputes Table~\ref{tab:stage2-cost} as a cost-matched comparison: what each stage costs per note against the \textsc{Full} macro-F1 it buys. Per-stage wall-clock is not instrumented separately; only end-to-end wall-clock is reported.

\begin{table}[t]
\floatconts{tab:cost-matched}{\caption{Cost-matched stage comparison, recomputed from Table~\ref{tab:stage2-cost} and the stage decomposition of Table~\ref{tab:stages}. Tok./note sums input and output LLM tokens. The gap branch is gap analysis plus candidate verification. $\Delta M$ is the marginal \textsc{Full} macro-F1 each stage adds over the row above (SFT baseline macro-F1: $0.195$ MIMIC-III, $0.153$ MIMIC-IV). Per-stage wall-clock is not separately instrumented (---); end-to-end wall-clock is $1.6$--$1.7$\,s/note on a single H200 at $96$ in-flight requests, versus ${\approx}31$--$56$\,ms/note for SFT only. Token sums use unrounded per-pass values, so they can differ in the last digit from sums of the rounded entries of Table~\ref{tab:stage2-cost}. The band verifier buys macro-F1 at roughly one sixth to one seventh of the gap branch's token cost per note.}}{%
\footnotesize
\setlength{\tabcolsep}{3pt}
\resizebox{\columnwidth}{!}{%
\begin{tabular}{lrrrr}
\toprule
Stage & Tok./note & Calls/note & s/note & $\Delta M$ \\
\midrule
\multicolumn{5}{l}{\emph{MIMIC-III \textup{\textsc{Full}}}} \\
SFT only (\textsc{sft\_high}) & $0$ & $0$ & $0.03$--$0.06$ & --- \\
\quad+band verify & $7.2$K & $0.99$ & --- & $+0.027$ \\
\quad+gap branch & $48.4$K & $8.50$ & --- & $+0.035$ \\
\quad=full pipeline & $55.6$K & $9.49$ & $1.6$ & $+0.062$ \\
\midrule
\multicolumn{5}{l}{\emph{MIMIC-IV \textup{\textsc{Full}}}} \\
SFT only (\textsc{sft\_high}) & $0$ & $0$ & $0.03$--$0.06$ & --- \\
\quad+band verify & $8.0$K & $1.00$ & --- & $+0.023$ \\
\quad+gap branch & $48.0$K & $8.07$ & --- & $+0.011$ \\
\quad=full pipeline & $55.9$K & $9.06$ & $1.7$ & $+0.034$ \\
\bottomrule
\end{tabular}}}
\end{table}

\section{LLM-Backbone Scale on the MDACE Full Pipeline}
\label{app:llm-scale}

This appendix compares three LLM backbones for the entire Stage-2 pipeline (band verifier $+$ gap analyst $+$ top-$N$ candidate verifier) on the MDACE prompt-development set ($89$ admissions, in-distribution vocabulary of $411$ codes). All three runs reuse the same Stage-1 SFT checkpoint and operate at the principled band (Appendix~\ref{app:setup}) of \citet{lipton2014thresholding}, with guideline injection on, \texttt{reasoning\_effort}{=}\texttt{low}, and band-verifier \texttt{chunk\_size}{=}$20$.

\begin{table}[t]
\floatconts{tab:llm-scale}{\caption{LLM-backbone scale on the MDACE full pipeline at the principled band (Appendix~\ref{app:setup}). Within the GPT-OSS family, scaling $6{\times}$ (20B$\to$120B) yields $+0.016$ micro-F1 but $-0.026$ macro-F1: the larger model's micro gain comes at the cost of rare-code coverage at this band. Qwen3.6-35B-A3B sits below both GPT-OSS variants on micro and macro, suggesting that, within the models tested, backbone family rather than parameter count is the dominant factor. Raising \texttt{reasoning\_effort} from \texttt{low} to \texttt{medium} closes the 20B$\leftrightarrow$120B macro-F1 gap to within $\pm 0.001$ ($0.575$ vs $0.576$). This is a development-set diagnostic on MDACE, single seed, with prompts developed with the 20B model.}}{%
\small
\setlength{\tabcolsep}{4pt}
\begin{tabular}{lrr}
\toprule
Backbone           & Micro-F1         & Macro-F1         \\
\midrule
GPT-OSS-20B        & $0.659$          & $\mathbf{0.572}$ \\
Qwen3.6-27B-FP8    & $0.608$          & $0.563$          \\
Qwen3.6-35B-A3B    & $0.645$          & $0.545$          \\
GPT-OSS-120B       & $\mathbf{0.675}$ & $0.546$          \\
\bottomrule
\end{tabular}}
\end{table}

\section{Verifier Prompt-Variant Sweep}
\label{app:variants}

We ran 10 verifier prompt variants on the MDACE prompt-development set ($89$ admissions, in-distribution codes) at the principled band (Appendix~\ref{app:setup}) of \citet{lipton2014thresholding}, single seed (Table~\ref{tab:variants}). $86$ of the $89$ notes have at least one in-band code, giving $568$ in-band verdicts per variant, $107$ of them gold-positive. MDACE is the prompt-development set, so this sweep is a development-set diagnostic. The variants span four classes of intervention: wording strictness, procedural-order inversion, schema reordering / framing, and architectural decoupling (LLM emits structured signals, deterministic Python policy decides). Variants V1 to V9 were produced under the same LLM-agent autoresearch protocol as the gap-analyst prompt (Appendix~\ref{app:ethics}); all ten are reported. The ten prompt and schema modules, the band-only scorer, and the sweep script as run are released in the \texttt{verifier\_variants/} folder of the accompanying codebase.

\begin{table}[t]
\floatconts{tab:variants}{\caption{Verifier prompt-variant sweep on the MDACE prompt-development set at the principled band (Appendix~\ref{app:setup}): $89$ admissions, $568$ in-band verdicts per variant, $107$ gold-positive (base rate $0.188$). As in Table~\ref{tab:variants-mimic-iii}, fa\_rate = FA/(FA+TR), fr\_rate = FR/(FR+TA), and precision = TA/(TA+FA); the top-$N$ column is the precision of accepted gap-fill candidates. Variants trade false accepts for false rejects, but in-band precision stays in $[0.291, 0.356]$, about two false accepts per true accept, and the ten Wilson $95\%$ intervals on precision all overlap: no intervention class escapes this. All rows are single-seed point estimates under vLLM-backed sampling. Macro-F1 denominator as in \S\ref{sec:metrics} (scorable and full-label denominators coincide on the MDACE in-distribution set).}}{%
\footnotesize
\setlength{\tabcolsep}{3pt}
\resizebox{\columnwidth}{!}{%
\begin{tabular}{lp{0.27\columnwidth}rrrrr}
\toprule
   &       & \multicolumn{3}{c}{in-band} & top-$N$ & combined \\
\cmidrule(lr){3-5} \cmidrule(lr){6-6} \cmidrule(lr){7-7}
ID & Class & fa\_rate & fr\_rate & precision & precision & macro-F1 \\
\midrule
V0 & wording (lenient)      & 0.425 & \textbf{0.140} & 0.319 & 0.135 & \textbf{0.572} \\
V1 & wording (strict)       & 0.330 & 0.290 & 0.333 & 0.128 & 0.567 \\
V2 & procedural             & 0.328 & 0.308 & 0.329 & 0.156 & 0.556 \\
V3 & architectural          & 0.210 & 0.607 & 0.302 & 0.173 & 0.526 \\
V4 & architectural          & 0.165 & 0.607 & \textbf{0.356} & 0.157 & 0.525 \\
V5 & framing                & 0.171 & 0.682 & 0.301 & 0.159 & 0.514 \\
V6 & signal-extractor       & \textbf{0.128} & 0.748 & 0.314 & 0.201 & 0.536 \\
V7 & framing                & 0.202 & 0.570 & 0.331 & \textbf{0.207} & 0.546 \\
V8 & framing                & 0.228 & 0.598 & 0.291 & 0.147 & 0.529 \\
V9 & procedural             & 0.213 & 0.598 & 0.305 & 0.205 & 0.533 \\
\bottomrule
\end{tabular}}}
\end{table}

Across all four intervention classes the variants move along one trade-off: in-band fa\_rate falls from $0.425$ (V0) to $0.128$ (V6) as fr\_rate rises from $0.140$ to $0.748$, while the precision of accepted in-band codes stays between $0.29$ and $0.36$ against a base rate of $0.19$. V0 (lenient baseline) attains the highest combined macro-F1 ($0.572$) and the lowest in-band fr\_rate ($0.140$): in this low-base-rate verification regime, accepting aggressively recovers more true positives than it admits false positives at the margin. The strictest variants (V3 to V6) reject more than $60\%$ of gold-positive band codes for a precision change of at most four points relative to V0, and lose $0.04$ to $0.06$ combined macro-F1. Precision of accepted top-$N$ candidates is lower still under every variant ($0.13$ to $0.21$), consistent with retrieval-side false-positive flooding (\S\ref{sec:discussion}) being a separate failure mode from in-band over-acceptance.

\paragraph{MIMIC-III in-band replication.}
We replicate three of the ten MDACE variants (V0, V4, V6, which span the MDACE fa\_rate range) on a random sample of $400$ of the $8{,}677$ MIMIC-III \textsc{Full} test admissions that have at least one in-band code (seed $314$, gpt-oss-20b with \texttt{reasoning\_effort}{=}\texttt{low}). Table~\ref{tab:variants-mimic-iii} reports per-variant in-band code-level counts on the sample plus the population V0/production-prompt tally over the full MIMIC-III in-band verification run. All three variants are scored on the same $4{,}384$ in-band codes; a code absent from a variant's output is counted as rejected, because the pipeline does not predict it.

\begin{table}[t]
\floatconts{tab:variants-mimic-iii}{\caption{Verifier prompt-variant sweep on MIMIC-III in-band notes; V0 is identical to the production band-verify prompt (sha256[:8] = \texttt{b1a20cb1}). All three variants are scored on the common set of $4{,}384$ in-band codes; codes absent from a variant's output ($164$ under V4, $54$ under V6) are counted as rejections, since the pipeline does not predict them. The V0${>}$V4${>}$V6 order in fa\_rate holds even if every such code is counted as an accept. Precision is TA/(TA+FA), the precision of accepted band codes; the base rate (TA+FR)/all is $0.193$ on the sample, $0.198$ on the population, and $0.188$ on MDACE. Wilson $95\%$ CIs: fa\_rate V0 $[0.514, 0.547]$, V4 $[0.200, 0.227]$, V6 $[0.155, 0.180]$; fr\_rate V0 $[0.337, 0.402]$, V4 $[0.706, 0.765]$, V6 $[0.742, 0.799]$; precision V0 $[0.205, 0.238]$, V4 $[0.203, 0.255]$, V6 $[0.217, 0.278]$. The three fa\_rate intervals are disjoint and the three precision intervals overlap. The V0 sample fa\_rate interval covers the population value $0.5385$ $[0.5349, 0.5421]$. The MDACE rows repeat Table~\ref{tab:variants} with counts: the V0${>}$V4${>}$V6 order in fa\_rate is the same on both corpora and precision is flat on both, but it sits closer to the base rate on MIMIC-III. The evaluated notes and candidate distributions differ, and MDACE gold is evidence-span-anchored while MIMIC-III gold is billing-code, so the cause of the weaker separation on MIMIC-III is not established (see \S\ref{sec:discussion:verifier}).}}{%
\footnotesize
\setlength{\tabcolsep}{2pt}
\resizebox{\columnwidth}{!}{%
\begin{tabular}{lrrrrrrr}
\toprule
Variant & TA & FA & TR & FR & fa\_rate & fr\_rate & precision \\
\midrule
\multicolumn{8}{l}{\emph{MIMIC-III in-band, $400$-note sample, common set ($n_\text{verdicts}{=}4{,}384$)}} \\
V0 lenient base   & $534$ & $1{,}878$ & $1{,}660$ & $312$ & $0.531$ & $0.369$ & $0.221$ \\
V4 arch.\ decoupl.& $223$ & $\phantom{0}756$  & $2{,}782$ & $623$ & $0.214$ & $0.736$ & $0.228$ \\
V6 signal-extr.   & $193$ & $\phantom{0}591$  & $2{,}947$ & $653$ & $0.167$ & $0.772$ & $0.246$ \\
\midrule
\multicolumn{8}{l}{\emph{MIMIC-III in-band, population (V0/production, $n_\text{verdicts}{=}91{,}756$)}} \\
V0 (population)   & $11{,}475$ & $39{,}611$ & $33{,}947$ & $6{,}723$ & $0.5385$ & $0.3694$ & $0.225$ \\
\midrule
\multicolumn{8}{l}{\emph{MDACE, same variants (Table~\ref{tab:variants}; $n_\text{verdicts}{=}568$)}} \\
V0 lenient base   & $92$ & $196$ & $265$ & $15$ & $0.425$ & $0.140$ & $0.319$ \\
V4 arch.\ decoupl.& $42$ & $\phantom{0}76$ & $385$ & $65$ & $0.165$ & $0.607$ & $0.356$ \\
V6 signal-extr.   & $27$ & $\phantom{0}59$ & $402$ & $80$ & $0.128$ & $0.748$ & $0.314$ \\
\bottomrule
\end{tabular}}}
\end{table}

\section{Further Stage-2 Ablations: Verification, Gap-Fill, and Retrieval}
\label{app:ablations}

\subsection*{Verification}

\paragraph{Verification band width (sensitivity check).}
This sweep was originally used to select $\theta_\text{high}$; under the principled framing of \citet{lipton2014thresholding} the band endpoints are read off the SFT validation curve as $[\tau^\star_\text{macro}, \tau^\star_\text{micro}]$ rather than tuned on MDACE, so we now report the sweep only as a sensitivity check on the band's upper endpoint. Fixing $\theta_\text{low}=\tau^\star_\text{macro}=0.125$ and sweeping $\theta_\text{high} \in \{0.2, \ldots, 0.9\}$ at $0.1$ granularity, Table~\ref{tab:band-width} reports SFT+verify micro/macro-F1 on MDACE at the principled lower endpoint. Micro-F1 is flat to within $0.013$ across $\theta_\text{high} \in [0.3, 0.9]$ and macro-F1 peaks at $\theta_\text{high}=0.3$, confirming that the upper endpoint is not load-bearing once $\theta_\text{low}$ is read off the SFT validation curve.

\begin{table}[t]
\floatconts{tab:band-width}{\caption{Verification band-width sweep on MDACE with SFT+verify (GPT-OSS-20B, low reasoning, \texttt{chunk\_size}$=20$), holding $\theta_\text{low}=\tau^\star_\text{macro}=0.125$ and varying $\theta_\text{high}$. Average ground-truth codes per note: $10.70$; ``Codes filtered'' is the per-note count of accepted predictions after verification. Reported as a sensitivity check; the principled upper endpoint $\tau^\star_\text{micro}=0.311$ is read off the SFT validation curve, not selected from this sweep.}}{%
\small
\setlength{\tabcolsep}{4pt}
\begin{tabular}{lrrr}
\toprule
$\theta_\text{high}$ & Micro-F1 & Macro-F1 & Codes filtered ($\mu \pm \sigma$) \\
\midrule
$0.2$ & $0.632$ & $0.571$ & $17.03 \pm 8.48$ \\
$0.3$ & $0.660$ & $\mathbf{0.576}$ & $15.80 \pm 7.85$ \\
$0.4$ & $0.666$ & $0.574$ & $15.30 \pm 7.35$ \\
$0.5$ & $0.666$ & $0.565$ & $14.90 \pm 7.17$ \\
$0.6$ & $0.672$ & $0.572$ & $14.79 \pm 7.15$ \\
$0.7$ & $\mathbf{0.672}$ & $0.569$ & $14.51 \pm 7.08$ \\
$0.8$ & $0.663$ & $0.548$ & $14.20 \pm 6.90$ \\
$0.9$ & $0.662$ & $0.550$ & $14.19 \pm 6.80$ \\
\bottomrule
\end{tabular}}
\end{table}

\paragraph{Verify-then-gap ordering (skip-band ablation).}
To test whether the verify-then-gap ordering contributes beyond just doing both stages, we re-ran Stage 2 on MIMIC-III FULL test with band-verify disabled: gap-analysis is conditioned directly on \textsc{sft\_high} ($\sigma \geq \tau^\star_\text{micro}{=}0.311$), and candidate-verify then prunes the top-$N$ retrieved candidates at the same operating point. Table~\ref{tab:order-ablation} reports the per-scope deltas.

\begin{table}[t]
\floatconts{tab:order-ablation}{\caption{Skip-band ablation on MIMIC-III \textsc{Full} test ($n{=}8{,}713$ admissions, $n_\text{codes}{=}8{,}929$) at $\tau{=}\tau^\star_\text{micro}{=}0.311$: full pipeline vs Stage-2 with band-verify disabled (gap-analysis conditioned directly on \textsc{sft\_high}). Band-verify trades a small in-dist macro precision gain ($-0.025$ macro on removal) for in-dist micro recall ($+0.016$ micro on removal); OOD micro/macro are statistically unchanged ($|\Delta|{\leq}0.005$), localising OOD recovery to candidate-verify rather than band-verify.}}{%
\small
\setlength{\tabcolsep}{3pt}
\begin{tabular}{llrrr}
\toprule
Scope & F1 & full pipeline & skip-band & $\Delta$ \\
\midrule
in-dist & micro & $0.551$ & $0.566$ & $+0.016$ \\
in-dist & macro & $0.331$ & $0.306$ & $-0.025$ \\
OOD     & micro & $0.085$ & $0.079$ & $-0.005$ \\
OOD     & macro & $0.112$ & $0.113$ & $+0.001$ \\
Full    & micro & $0.540$ & $0.552$ & $+0.012$ \\
Full    & macro & $0.257$ & $0.241$ & $-0.016$ \\
\bottomrule
\end{tabular}}
\end{table}

\paragraph{Mutual-exclusivity ablation.}
Candidate-verify enforces a mutual-exclusivity constraint at most one confirmed code per extracted term (\S\ref{sec:method-llm}). We re-ran candidate-verify on MIMIC-III FULL test with the constraint disabled, holding band-verify output constant; Table~\ref{tab:mutex-ablation} reports the global and per-chapter deltas at $\tau{=}\tau^\star_\text{micro}{=}0.311$.

\begin{table}[t]
\floatconts{tab:mutex-ablation}{\caption{Mutual-exclusivity ablation on MIMIC-III \textsc{Full} test at $\tau{=}\tau^\star_\text{micro}{=}0.311$ (full vocab $n_\text{codes}{=}8{,}929$). Removing the mutex constraint costs $1.55$ micro-F1 points at near-zero macro change, with a $+37\%$ inflation in verified-correct candidate volume; $31/36$ chapters move in the expected direction (worse without mutex). Mutex is a measured precision lever rather than a conjectured one. The two genitourinary/urinary chapters move in the opposite direction (mutex over-suppresses legitimate co-occurrences in that pair), surfaced as a calibration limitation rather than a rule-set refactor.}}{%
\footnotesize
\setlength{\tabcolsep}{2pt}
\begin{tabular}{lrr}
\toprule
Arm & micro-F1 & macro-F1 \\
\midrule
baseline (with mutex)   & $0.5399$ & $0.2566$ \\
ablation (no mutex)     & $0.5244$ & $0.2550$ \\
$\Delta$                & $-0.0155$ & $-0.0016$ \\
\bottomrule
\end{tabular}

\vspace{0.4em}
\resizebox{\columnwidth}{!}{%
\begin{tabular}{lrrr}
\toprule
Chapter (top-5 movers) & $n_\text{codes}$ & baseline macro & $\Delta$ \\
\midrule
PCS-5 Op.\ Nose / Mouth / Pharynx & $95$  & $0.1734$ & $-0.0200$ \\
PCS-2 Op.\ Endocrine              & $32$  & $0.1594$ & $-0.0188$ \\
PCS-12 Op.\ Female Genital        & $78$  & $0.1568$ & $-0.0175$ \\
PCS-1 Op.\ Nervous                & $88$  & $0.2297$ & $-0.0110$ \\
ICD9-7 Circulatory                & $420$ & $0.2292$ & $-0.0092$ \\
\midrule
\multicolumn{4}{l}{\emph{Counter-direction (mutex over-suppresses):}} \\
ICD9-10 Genitourinary             & ---   & ---      & $+0.0152$ \\
PCS-10 Op.\ Urinary               & ---   & ---      & $+0.0087$ \\
\bottomrule
\end{tabular}}}
\end{table}

\paragraph{Per-class threshold pilot.}
For the top-$50$ MIMIC-III ICD-9 codes by training-set frequency, we sweep per-class thresholds on the SFT validation split, pick the per-class F1-optimal, and re-evaluate on test. The non-head $3{,}631$ codes keep the global threshold $\tau^\star_\text{macro}{=}0.125$. Table~\ref{tab:per-class-thresholds} reports the top-10 positive movers (test-set $\Delta$F1) and the single regressor.

\begin{table}[t]
\floatconts{tab:per-class-thresholds}{\caption{Per-class threshold pilot on MIMIC-III: top movers among the $50$ head codes. Test-set macro-F1 on the top-50 codes rises from $0.6395$ (global $\tau^\star_\text{macro}$) to $0.6868$ (per-class), a $+0.0474$ improvement; overall macro and micro F1 also improve marginally ($+0.0006$ macro, $+0.0105$ micro). $49/50$ head codes improve; the single regressor (V15.82 ``personal history of tobacco use'', $-0.015$) is a low-frequency history-flag where the validation-tuned threshold over-fits the small positive count. The top-$50$ macro-F1 is invariant to the macro denominator (all 50 head codes have test support).}}{%
\small
\setlength{\tabcolsep}{3pt}
\begin{tabular}{lrrr}
\toprule
Code      & $n_\text{val pos}$ & $\tau_\text{pc}$ & test $\Delta$F1 \\
\midrule
$V58.61$  & $\phantom{0}445$  & $0.397$ & $+0.1091$ \\
$37.23$   & $\phantom{0}263$  & $0.473$ & $+0.1021$ \\
$276.1$   & $\phantom{0}321$  & $0.340$ & $+0.0957$ \\
$496$     & $\phantom{0}458$  & $0.528$ & $+0.0953$ \\
$96.71$   & $\phantom{0}893$  & $0.493$ & $+0.0932$ \\
$311$     & $\phantom{0}348$  & $0.426$ & $+0.0881$ \\
$272.0$   & $\phantom{0}593$  & $0.395$ & $+0.0850$ \\
$410.71$  & $\phantom{0}328$  & $0.428$ & $+0.0830$ \\
$272.4$   & $\phantom{0}982$  & $0.340$ & $+0.0776$ \\
$37.22$   & $\phantom{0}344$  & $0.333$ & $+0.0769$ \\
\midrule
\multicolumn{4}{l}{\emph{Regressor (1/50):}} \\
$V15.82$  & $\phantom{0}300$  & $0.295$ & $-0.0149$ \\
\bottomrule
\end{tabular}}
\end{table}

\subsection*{Gap-Fill and Prompt Search}

\paragraph{Prompt search.}
Following \citet{karpathy2026autoresearch}, an LLM agent proposes a single gap-analyst prompt modification per iteration, re-runs the full pipeline on the development split, and retains the change only if combined macro-F1 improves; we ran nine such iterations. All MIMIC-III results are reported on splits never seen during prompt search.

\paragraph{Other Stage-2 settings.}
We use \texttt{reasoning\_effort}{=}\texttt{low}: Extract+search at \texttt{medium} gains marginally on MDACE at ${\approx}5\times$ the token cost. We use \texttt{top\_n}{=}$5$ for gap-verify based on a sweep under the earlier gap-then-verify ordering, where \texttt{top\_n}{=}$5$ marginally outperformed \texttt{top\_n}{=}$10$; the sweep has not been re-run under the current verify-SFT-first regime, and we treat the choice as fixed.

\subsection*{Retrieval Grounding}

\paragraph{Search-miss categories.}
Table~\ref{tab:search-miss} reports per-category counts for the $177$ false-negative gold codes on the MDACE $89$-note span subset. The subset is the $89$ of MDACE's $308$ admissions for which the Stage-2 pipeline has cached LLM artifacts (in-band verifier, gap-fill term extraction, top-$N$ candidate retrieval, and candidate-verifier verdicts) under the GPT-OSS-20B prompt-development configuration. False-negatives are gold codes absent from the hybrid pipeline's final predictions on each note, where final predictions compose SFT-high at $\tau^\star_\text{micro}{=}0.311$ (the MIMIC-III SFT classifier applied to the MDACE notes) with the band-verifier-confirmed and candidate-verifier-confirmed code sets. Categories are assigned by a deterministic rule grounded in MDACE evidence spans: a FN gold code is \emph{ambiguity} if present in the union of top-$N$ retrieval candidates; \emph{hierarchy mismatch} if absent from that union but another code sharing its $3$-digit (diagnoses) or $2$-digit (procedures) period-stripped prefix is present; and \emph{not retrieved} otherwise, conditional on MDACE coders having annotated at least one in-note evidence span for that code (a fifth branch, \emph{not\_attempted}, fires only when no gap-fill terms were extracted on the note). The not-retrieved rule inspects only the retrieved candidate set, so it cannot separate a concept the gap analyst never extracted from an extracted term that retrieval failed to match. All $177$ FN codes had at least one MDACE span, and all $89$ events had at least one extracted gap-fill term, so the \emph{un-spannable} and \emph{not\_attempted} buckets are both empty and every FN is classified into one of the three reported categories.

\begin{table}[t]
\floatconts{tab:search-miss}{\caption{Search-miss diagnosis on the MDACE $89$-note span subset (development set; $177$ FN gold codes). Categories assigned by a deterministic MDACE-span-grounded rule. Not-retrieved codes dominate the failures ($70.6\%$, Wilson $95\%$ CI $[63.5\%, 76.8\%]$); the rule cannot separate extraction misses from retrieval misses.}}{%
\small
\setlength{\tabcolsep}{2pt}
\begin{tabular}{lrrp{0.30\columnwidth}}
\toprule
Category             & Count & \%     & Description \\
\midrule
Not retrieved        & $125$ & $70.6\%$ & Neither code nor hierarchy prefix among retrieved candidates; note has annotated evidence \\
Hierarchy mismatch   &  $36$ & $20.3\%$ & Parent in gold; specific child not retrieved \\
Ambiguity            &  $16$ &  $9.0\%$ & Code in top-$N$ but oracle picked another \\
\bottomrule
\end{tabular}}
\end{table}

\paragraph{Evidence-span grounding rates.}
Table~\ref{tab:grounding} reports per-decision-class grounding rates on the MDACE $89$-note span subset, computed as token-F1 between the LLM's \texttt{evidence\_quote} and the annotated evidence span at threshold $\tau{=}0.3$. Spannable verifier decisions (those for codes with at least one annotated span on the note) account for $107/568$ verifier outputs; the remainder lack ground-truth evidence locations and are excluded. By construction these are gold codes, so the two verifier rows are correct accepts and false rejects.

\begin{table}[t]
\floatconts{tab:grounding}{\caption{Evidence-span grounding rates on the MDACE $89$-note span subset (token-F1 threshold $0.3$). Gap-fill recoveries ground $1.2\times$ more often than gap-fill errors, and band-verifier correct accepts ground at $13\%$. Every rate is a lower bound: a verdict whose quote failed the exact-match check carries no quote and cannot ground, which applies to $37.5\%$ of accepted band verdicts ($108$ of $288$) and $64.2\%$ of accepted candidate verdicts ($380$ of $592$) on this set (Appendix~\ref{app:limitations}).}}{%
\small
\setlength{\tabcolsep}{4pt}
\begin{tabular}{lrr}
\toprule
Decision class & In-span (\%) & $n$ \\
\midrule
\multicolumn{3}{l}{\emph{Band verifier, gold codes with an annotated span}} \\
\quad accepted (correct accept) &  $13.0$ &  $12/92$ \\
\quad rejected (false reject)   &   $0.0$ &  $0/15$  \\
\midrule
\multicolumn{3}{l}{\emph{Gap-fill (confirmed adds)}} \\
\quad recovery (TP)      &   $6.2$ &   $5/81$  \\
\quad errors (FP) &   $5.3$ &  $27/511$ \\
\bottomrule
\end{tabular}}
\end{table}

\section{Precision/Recall Decompositions}
\label{app:cost}

\paragraph{Bootstrap protocol.}
All $95\%$ confidence intervals reported in this paper come from $1{,}000$ admission-level bootstrap resamples (seed $314$). Per-cell intervals are normal-approximation: $\hat{\theta}\pm 1.96\cdot\widehat{\mathrm{SE}}_\text{boot}$, which absorbs the rare-class-dropout bias that displaces the percentile and basic intervals on long-tail macro-F1. Paired contrasts (e.g.\ hybrid vs SFT@$\tau^\star_\text{macro}$ on \textsc{Full} macro-F1) use the same resamples to compute a paired-bootstrap $p$-value on the per-resample $\Delta$. This is the canonical description for every CI in the paper; Tables~\ref{tab:main} and~\ref{tab:stages} omit CIs to keep the main-body layout single-column-clean, and refer here for full uncertainty quantification.

\paragraph{Precision/recall/F1 decomposition.}
Table~\ref{tab:pr-decomp-prf} carries the per-precision/recall/F1 micro and macro decomposition for every MIMIC-III and MIMIC-IV row of Tables~\ref{tab:main} and \ref{tab:stages} at the principled band (Appendix~\ref{app:setup}); CIs follow the bootstrap protocol above.

\begin{table*}[!htbp]
\floatconts{tab:pr-decomp-prf}{\caption{Precision, recall, and F1 (micro and macro) decomposition for every \textsc{MIMIC-III} and \textsc{MIMIC-IV} row of Tables~\ref{tab:main} and~\ref{tab:stages}. Bracketed subscripts are $95\%$ bootstrap CIs (1,000 admission-level resamples, seed~314; normal-approximation interval $\hat{\theta}\pm 1.96\cdot\widehat{\mathrm{SE}}_{\text{boot}}$). \textsc{OOD} rows are omitted for SFT-only configurations because OOD codes are unreachable by construction (SFT vocabulary $|C|{=}3{,}681$ on MIMIC-III, $|C|{=}7{,}942$ on MIMIC-IV). \textsc{+gap\_fill} is the raw retrieved-candidate union prior to verification, reported point-only as in Table~\ref{tab:stages}.}}{%
\footnotesize
\setlength{\tabcolsep}{3pt}
\resizebox{\textwidth}{!}{%
\begin{tabular}{llcccccc}
\toprule
& & \multicolumn{3}{c}{Micro} & \multicolumn{3}{c}{Macro} \\
\cmidrule(lr){3-5} \cmidrule(lr){6-8}
Method & Scope & P & R & F1 & P & R & F1 \\
\midrule
\multicolumn{8}{l}{\textit{MIMIC-III (ICD-9-CM, $|C|=3{,}681$)}}\\
\midrule
SFT only ($\tau{=}\tau^\star_\text{macro}$) & \textsc{InDist} & $0.451_{[.448,.453]}$ & $0.726_{[.723,.730]}$ & $0.556_{[.554,.559]}$ & $0.305_{[.300,.310]}$ & $0.432_{[.427,.438]}$ & $0.332_{[.327,.336]}$ \\
 & \textsc{Full} & $0.451_{[.448,.453]}$ & $0.713_{[.709,.716]}$ & $0.552_{[.550,.555]}$ & $0.201_{[.197,.206]}$ & $0.285_{[.280,.291]}$ & $0.219_{[.215,.223]}$ \\
SFT only ($\tau{=}\tau^\star_\text{micro}$, \textsc{sft\_high}) & \textsc{InDist} & $0.636_{[.633,.639]}$ & $0.591_{[.587,.595]}$ & $0.613_{[.610,.616]}$ & $0.345_{[.339,.351]}$ & $0.297_{[.292,.302]}$ & $0.295_{[.291,.300]}$ \\
 & \textsc{Full} & $0.636_{[.633,.639]}$ & $0.580_{[.576,.584]}$ & $0.607_{[.604,.610]}$ & $0.228_{[.223,.233]}$ & $0.196_{[.192,.200]}$ & $0.195_{[.191,.199]}$ \\
\quad\textsc{+band\_verify} & \textsc{Full} & $0.516_{[.514,.519]}$ & $0.664_{[.660,.668]}$ & $0.581_{[.578,.584]}$ & $0.220_{[.216,.225]}$ & $0.258_{[.253,.263]}$ & $0.222_{[.218,.226]}$ \\
\quad\textsc{+gap\_fill} (raw) & \textsc{Full} & $0.255$ & $0.698$ & $0.373$ & $0.152$ & $0.379$ & $0.191$ \\
\textbf{Hybrid (ours)} & \textsc{InDist} & $0.458_{[.455,.460]}$ & $0.692_{[.688,.696]}$ & $0.551_{[.548,.553]}$ & $0.304_{[.299,.310]}$ & $0.430_{[.424,.436]}$ & $0.331_{[.326,.336]}$ \\
 & \textsc{OOD} & $0.061_{[.054,.068]}$ & $0.138_{[.124,.152]}$ & $0.085_{[.076,.093]}$ & $0.112_{[.101,.123]}$ & $0.134_{[.123,.146]}$ & $0.112_{[.102,.122]}$ \\
 & \textsc{Full} & $0.447_{[.444,.450]}$ & $0.682_{[.678,.685]}$ & $0.540_{[.537,.542]}$ & $0.239_{[.234,.244]}$ & $0.330_{[.324,.335]}$ & $0.257_{[.252,.261]}$ \\
\midrule
\multicolumn{8}{l}{\textit{MIMIC-IV (ICD-10-CM, $|C|=7{,}942$)}}\\
\midrule
SFT only ($\tau{=}\tau^\star_\text{macro}$) & \textsc{InDist} & $0.427_{[.425,.429]}$ & $0.730_{[.727,.732]}$ & $0.539_{[.537,.540]}$ & $0.274_{[.270,.277]}$ & $0.418_{[.414,.422]}$ & $0.306_{[.302,.309]}$ \\
 & \textsc{Full} & $0.427_{[.425,.429]}$ & $0.712_{[.710,.714]}$ & $0.534_{[.532,.535]}$ & $0.156_{[.153,.159]}$ & $0.239_{[.235,.242]}$ & $0.174_{[.172,.177]}$ \\
SFT only ($\tau{=}\tau^\star_\text{micro}$, \textsc{sft\_high}) & \textsc{InDist} & $0.646_{[.644,.649]}$ & $0.577_{[.574,.579]}$ & $0.610_{[.608,.612]}$ & $0.313_{[.309,.317]}$ & $0.272_{[.268,.275]}$ & $0.268_{[.265,.271]}$ \\
 & \textsc{Full} & $0.646_{[.644,.649]}$ & $0.563_{[.560,.565]}$ & $0.602_{[.600,.604]}$ & $0.178_{[.175,.181]}$ & $0.155_{[.152,.158]}$ & $0.153_{[.151,.156]}$ \\
\quad\textsc{+band\_verify} & \textsc{Full} & $0.509_{[.507,.510]}$ & $0.651_{[.648,.653]}$ & $0.571_{[.569,.573]}$ & $0.174_{[.172,.177]}$ & $0.207_{[.204,.210]}$ & $0.176_{[.173,.178]}$ \\
\quad\textsc{+gap\_fill} (raw) & \textsc{Full} & $0.311$ & $0.671$ & $0.425$ & $0.138$ & $0.258$ & $0.158$ \\
\textbf{Hybrid (ours)} & \textsc{InDist} & $0.470_{[.469,.472]}$ & $0.677_{[.674,.679]}$ & $0.555_{[.553,.557]}$ & $0.286_{[.282,.289]}$ & $0.384_{[.380,.388]}$ & $0.302_{[.299,.305]}$ \\
 & \textsc{OOD} & $0.049_{[.044,.054]}$ & $0.048_{[.043,.053]}$ & $0.049_{[.044,.054]}$ & $0.035_{[.031,.038]}$ & $0.043_{[.039,.046]}$ & $0.035_{[.032,.038]}$ \\
 & \textsc{Full} & $0.463_{[.462,.465]}$ & $0.662_{[.659,.664]}$ & $0.545_{[.543,.547]}$ & $0.178_{[.175,.181]}$ & $0.237_{[.234,.241]}$ & $0.187_{[.184,.190]}$ \\
\bottomrule
\end{tabular}}}
\end{table*}

\paragraph{Ranking metrics.}
Table~\ref{tab:pr-decomp-topk} reports threshold-free ranking metrics (P@$k$, R@$k$ for $k\in\{8,15\}$, and R-precision) for the SFT classifier on MIMIC-III and MIMIC-IV; pipeline stages emit binary code sets without a native code ranking and are excluded by construction.

\begin{table*}[!htbp]
\floatconts{tab:pr-decomp-topk}{\caption{Ranking metrics for the SFT classifier (Qwen3-4B-Base) on MIMIC-III and MIMIC-IV. Top-$k$ and R-precision are properties of the ranked logit output and are independent of the decision threshold $\tau$, so a single SFT row per scope suffices. Pipeline stages (\textsc{+band\_verify}, \textsc{+gap\_fill}, Hybrid) emit binary code sets without a native ranking and are omitted. CIs as in Table~\ref{tab:pr-decomp-prf} (1,000 resamples, seed~314).}}{%
\footnotesize
\setlength{\tabcolsep}{4pt}
\begin{tabular}{llccccc}
\toprule
Method & Scope & P@8 & P@15 & R@8 & R@15 & R-prec \\
\midrule
\multicolumn{7}{l}{\textit{MIMIC-III (ICD-9-CM, $|C|=3{,}681$)}}\\
\midrule
SFT (any $\tau$) & \textsc{InDist} & $0.744_{[.740,.749]}$ & $0.580_{[.576,.584]}$ & $0.458_{[.454,.462]}$ & $0.631_{[.627,.636]}$ & $0.624_{[.621,.627]}$ \\
SFT (any $\tau$) & \textsc{Full} & $0.744_{[.740,.749]}$ & $0.580_{[.576,.584]}$ & $0.448_{[.444,.452]}$ & $0.619_{[.615,.623]}$ & $0.617_{[.614,.620]}$ \\
\midrule
\multicolumn{7}{l}{\textit{MIMIC-IV (ICD-10-CM, $|C|=7{,}942$)}}\\
\midrule
SFT (any $\tau$) & \textsc{InDist} & $0.728_{[.725,.732]}$ & $0.574_{[.571,.577]}$ & $0.447_{[.445,.450]}$ & $0.616_{[.613,.618]}$ & $0.610_{[.607,.612]}$ \\
SFT (any $\tau$) & \textsc{Full} & $0.728_{[.725,.732]}$ & $0.574_{[.571,.577]}$ & $0.435_{[.433,.438]}$ & $0.600_{[.597,.603]}$ & $0.602_{[.599,.604]}$ \\
\bottomrule
\end{tabular}}
\end{table*}

\paragraph{Calibration.}
Table~\ref{tab:pr-decomp-cal} is the calibration block on MIMIC-III and MIMIC-IV: exact-match ratio (EMR) and mean predicted codes per note. The three sub-tables share the same row order and CI methodology as Table~\ref{tab:main}.

\begin{table*}[!htbp]
\floatconts{tab:pr-decomp-cal}{\caption{Calibration check on MIMIC-III and MIMIC-IV. EMR is the fraction of admissions whose predicted code set exactly equals the gold set (after intersecting both with the scope vocabulary). Codes/note is the mean predicted-set cardinality. Codes/note is invariant to scope for predictors whose output is a subset of \textsc{InDist} (SFT-only and \textsc{+band\_verify}); the \textsc{OOD} row for Hybrid reflects only the candidate-verifier additions to the OOD vocabulary. CIs as in Table~\ref{tab:pr-decomp-prf} (1,000 resamples, seed~314).}}{%
\footnotesize
\setlength{\tabcolsep}{6pt}
\begin{tabular}{llcc}
\toprule
Method & Scope & EMR & Codes/note \\
\midrule
\multicolumn{4}{l}{\textit{MIMIC-III (ICD-9-CM, $|C|=3{,}681$)}}\\
\midrule
SFT only ($\tau{=}\tau^\star_\text{macro}$) & \textsc{InDist} & $0.000_{[-.000,.000]}$ & $24.83_{[24.58,25.08]}$ \\
 & \textsc{Full} & $0.000_{[-.000,.000]}$ & $24.83_{[24.58,25.08]}$ \\
SFT only ($\tau{=}\tau^\star_\text{micro}$, \textsc{sft\_high}) & \textsc{InDist} & $0.004_{[.003,.006]}$ & $14.32_{[14.18,14.46]}$ \\
 & \textsc{Full} & $0.003_{[.002,.004]}$ & $14.32_{[14.18,14.46]}$ \\
\quad\textsc{+band\_verify} & \textsc{Full} & $0.001_{[.000,.002]}$ & $20.17_{[19.98,20.37]}$ \\
\quad\textsc{+gap\_fill} (raw) & \textsc{Full} & $0.000$ & $42.93$ \\
\textbf{Hybrid (ours)} & \textsc{InDist} & $0.001_{[.000,.001]}$ & $23.30_{[23.08,23.51]}$ \\
 & \textsc{OOD} & $0.484_{[.474,.494]}$ & $0.65_{[0.63,0.67]}$ \\
 & \textsc{Full} & $0.000_{[-.000,.001]}$ & $23.95_{[23.73,24.17]}$ \\
\midrule
\multicolumn{4}{l}{\textit{MIMIC-IV (ICD-10-CM, $|C|=7{,}942$)}}\\
\midrule
SFT only ($\tau{=}\tau^\star_\text{macro}$) & \textsc{InDist} & $0.001_{[.000,.001]}$ & $27.10_{[26.91,27.30]}$ \\
 & \textsc{Full} & $0.001_{[.000,.001]}$ & $27.10_{[26.91,27.30]}$ \\
SFT only ($\tau{=}\tau^\star_\text{micro}$, \textsc{sft\_high}) & \textsc{InDist} & $0.006_{[.005,.007]}$ & $14.16_{[14.05,14.26]}$ \\
 & \textsc{Full} & $0.005_{[.004,.006]}$ & $14.16_{[14.05,14.26]}$ \\
\quad\textsc{+band\_verify} & \textsc{Full} & $0.002_{[.002,.003]}$ & $20.81_{[20.66,20.95]}$ \\
\quad\textsc{+gap\_fill} (raw) & \textsc{Full} & $0.000$ & $35.04$ \\
\textbf{Hybrid (ours)} & \textsc{InDist} & $0.002_{[.001,.002]}$ & $22.83_{[22.68,22.99]}$ \\
 & \textsc{OOD} & $0.555_{[.548,.562]}$ & $0.39_{[0.38,0.40]}$ \\
 & \textsc{Full} & $0.001_{[.001,.002]}$ & $23.22_{[23.06,23.37]}$ \\
\bottomrule
\end{tabular}}
\end{table*}

\section{Delta Attribution}
\label{app:delta-attribution}

Table~\ref{tab:delta} attributes each code added by the pipeline (relative to \textsc{sft\_high}) to one of four categories: verifier recoveries (TPs admitted from the verification band), verifier false-accepts (FPs admitted from the band), gap-fill recoveries (TPs retrieved by gap-fill and confirmed), and gap-fill errors (FPs retrieved and confirmed). The error-to-recovery ratio cited inline in \S\ref{sec:results:oracle} is computed from these counts.

\begin{table}[t]
\floatconts{tab:delta}{\caption{Delta attribution: for every code the pipeline adds vs \textsc{sft\_high} ($\tau{=}\tau^\star_\text{micro}$), the combined verifier-plus-gap-fill error-to-recovery ratio is ${\sim}5.2$--$5.6$ across MIMIC-III and MIMIC-IV. The combined ratio is dataset-invariant within $\pm 0.4$ across the two datasets ($8{,}713$ vs $19{,}801$ admissions; $3{,}681$ vs $7{,}942$ in-vocabulary codes), pointing to a structural property of the verification mechanism rather than dataset-specific noise. Band-verifier decisions account for $55\%$ of added false positives ($39{,}542$ of $72{,}539$) and $82\%$ of recoveries ($11{,}451$ of $13{,}902$) on MIMIC-III, and for $58\%$ ($103{,}348$ of $177{,}773$) and $89\%$ ($28{,}342$ of $31{,}788$) on MIMIC-IV; these shares do not depend on the order of the oracle ablation (\S\ref{sec:results:oracle}). The component ratios diverge: gap-fill alone is more error-prone on MIMIC-IV because the larger ICD-10 candidate space inflates retrieval false positives faster than the verifier can prune them.}}{%
\small
\setlength{\tabcolsep}{4pt}
\begin{tabular}{lrr}
\toprule
Category (vs \textsc{sft\_high})       & MIMIC-III & MIMIC-IV \\
\midrule
Verifier recovery (TP$+1$)             &  $11{,}451$ &  $28{,}342$ \\
Verifier false-accept (FP$+1$)         &  $39{,}542$ & $103{,}348$ \\
Gap-fill recovery (TP$+1$)             &   $2{,}451$ &   $3{,}446$ \\
Gap-fill error (FP$+1$)                &  $32{,}997$ &  $74{,}425$ \\
\midrule
verifier FP/TP ratio                   & $3.45{:}1$  & $3.65{:}1$ \\
gap-fill FP/TP ratio                   & $13.5{:}1$  & $21.6{:}1$ \\
combined FP/TP ratio                   & $5.22{:}1$  & $5.59{:}1$ \\
\bottomrule
\end{tabular}}
\end{table}

\section{Per-ICD-Chapter and Frequency-Stratified Breakdowns}
\label{app:chapters}

\noindent\emph{Note.} All tables and figures in this appendix are reported at the principled band (Appendix~\ref{app:setup}); CIs as in Table~\ref{tab:pr-decomp-prf}.

\paragraph{Per-chapter F1 deltas.}
Figures~\ref{fig:chapter-stage-diag} and \ref{fig:chapter-stage-proc} report per-chapter $\Delta_\text{bv}$, $\Delta_\text{gf}$, $\Delta_\text{vgf}$, and $\Delta_\text{tot}$ with bootstrap $95\%$ CIs ($1{,}000$ resamples, seed $314$) for every kept chapter on the MIMIC-III \textsc{Full} subset, separated by code type, and back the body summary in \S\ref{sec:results:stages}. Chapters that do not meet the $30$-event minimum-support gate are omitted ($4$ of $36$ on \textsc{Full}, $13$ of $36$ on \textsc{OOD}). Diagnosis chapters (Figure~\ref{fig:chapter-stage-diag}) are dominated by positive $\Delta_\text{bv}$ with mostly mild $\Delta_\text{gf}$ swings; \emph{Perinatal Period} is the deepest swinger ($-0.686 \to +0.494$). Procedure chapters (Figure~\ref{fig:chapter-stage-proc}) show much larger $\Delta_\text{gf}$ damage, with ten of fourteen kept chapters dropping more than $-0.20$ before \textsc{verify\_gap\_fill}; the candidate verifier only partially recovers this, leaving thirteen of the fourteen kept procedure chapters net-negative on $\Delta_\text{tot}$. The deepest are \emph{Operations on the Urinary System} ($-0.380$), \emph{Female Genital Organs} ($-0.117$), and \emph{Musculoskeletal} ($-0.079$); the only net-positive procedure chapter is \emph{Op.\ Nose, Mouth, and Pharynx} ($+0.106$).

\begin{figure*}[t]
\floatconts{fig:chapter-stage-diag}{\caption{Diagnosis chapters (ICD-9-CM): per-chapter $\Delta\text{F1}$ at each pipeline stage on the MIMIC-III \textsc{Full} subset. Rows ordered by $\Delta_\text{tot}$. CIs as in Table~\ref{tab:pr-decomp-prf} ($1{,}000$ resamples).}}{%
\includegraphics[width=0.9\textwidth]{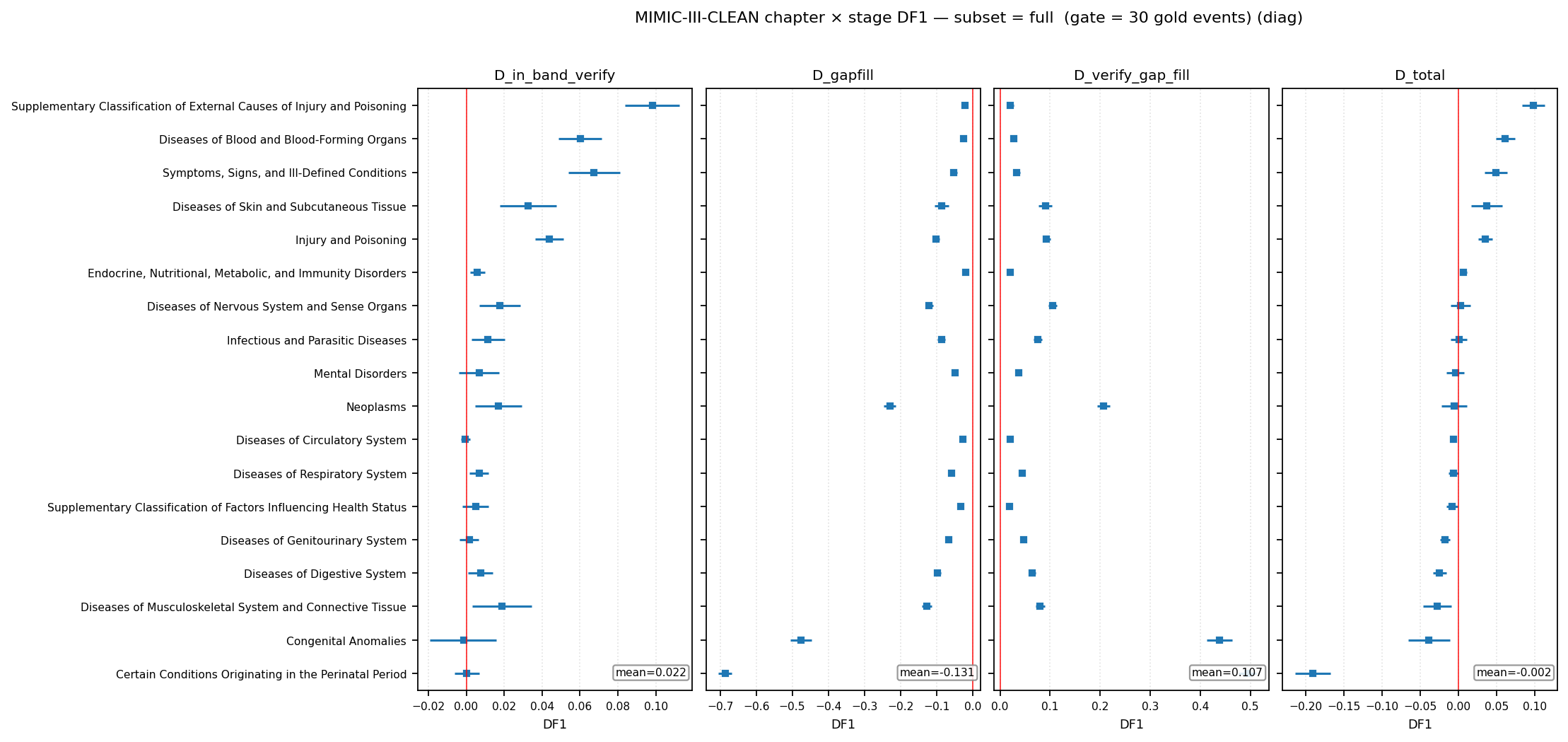}}
\end{figure*}

\begin{figure*}[t]
\floatconts{fig:chapter-stage-proc}{\caption{Procedure chapters (ICD-9-PCS): per-chapter $\Delta\text{F1}$ at each pipeline stage on the MIMIC-III \textsc{Full} subset. Rows ordered by $\Delta_\text{tot}$. CIs as in Table~\ref{tab:pr-decomp-prf} ($1{,}000$ resamples). Gap-fill swings are systematically larger than for diagnoses.}}{%
\includegraphics[width=0.9\textwidth]{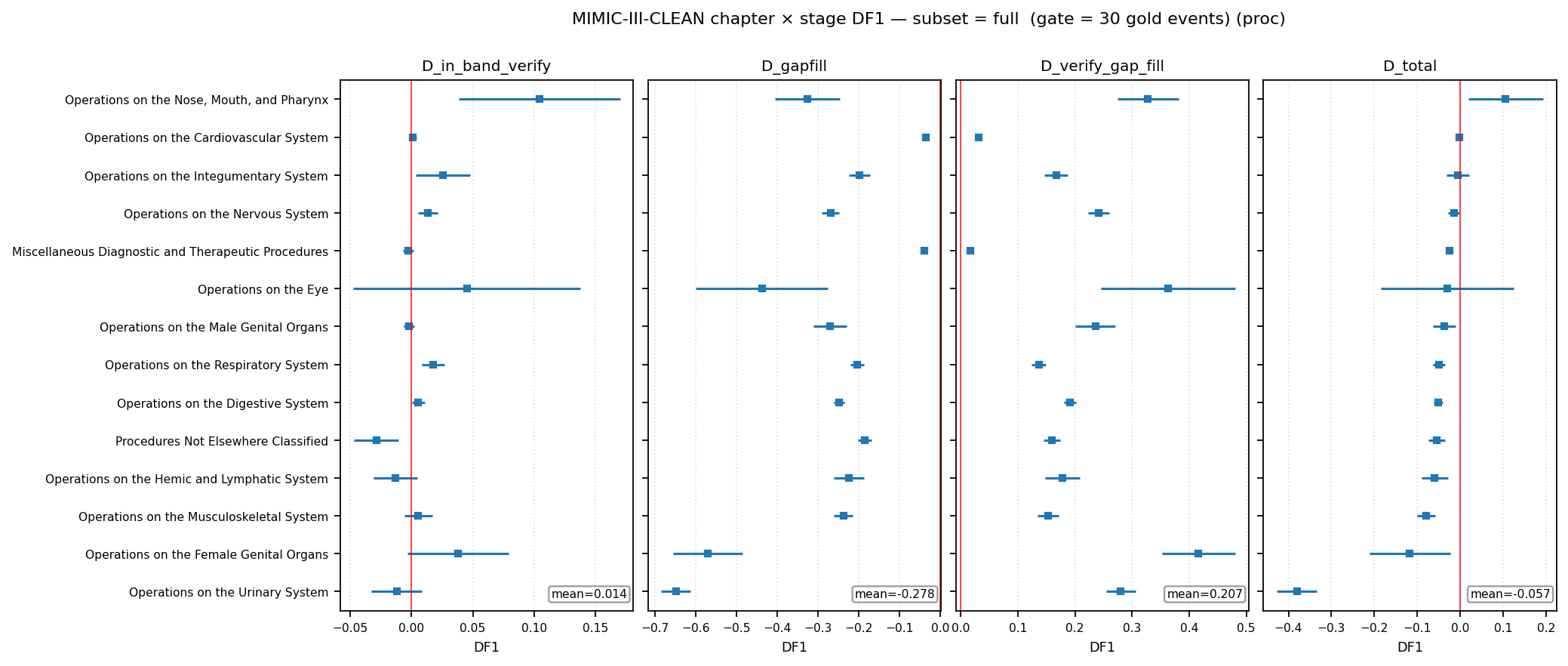}}
\end{figure*}

\paragraph{False-positive source by frequency band.}
Table~\ref{tab:fp-by-band} decomposes the verifier false acceptance and gap-fill error totals from Table~\ref{tab:delta} across four frequency bands at the principled band (Appendix~\ref{app:setup}). Verifier false-accepts concentrate in head and torso ($92\%$ of verifier FP), where the SFT classifier's mid-band predictions are dense; gap-fill errors spread sharply rarer ($49\%$ in the tail or OOD bins, vs $8\%$ for the verifier), reflecting that retrieval populates rare-code slots whose candidates the candidate verifier then fails to reject. The OOD column is non-zero only for gap-fill since the band verifier only sees in-vocabulary codes.

\begin{table}[t]
\floatconts{tab:fp-by-band}{\caption{False-positive source split by frequency band on MIMIC-III at the principled band (Appendix~\ref{app:setup}). Verifier false-acceptance concentrates in head and torso (where the SFT band $[\theta_\text{low}, \theta_\text{high})$ predicts densely); gap-fill error spreads to rare-and-unseen bins, reflecting that retrieval populates rare-code slots.}}{%
\small
\setlength{\tabcolsep}{4pt}
\resizebox{\columnwidth}{!}{%
\begin{tabular}{lrrr}
\toprule
Band & Verifier FA & Gap-fill err.\ & Total FP \\
\midrule
Head ($>$$1000$)   & $13{,}146$ & $4{,}875$  & $18{,}021$ \\
Torso ($51$--$1000$) & $23{,}274$ & $12{,}111$ & $35{,}385$ \\
Tail ($1$--$50$)   &  $3{,}122$ & $8{,}124$  & $11{,}246$ \\
OOD (not in train) &      $0$    & $7{,}887$  &  $7{,}887$ \\
\midrule
Total              & $39{,}542$ & $32{,}997$ & $72{,}539$ \\
\bottomrule
\end{tabular}}}
\end{table}

\paragraph{Frequency-stratified F1.}
Table~\ref{tab:freq-band} reports code-level micro and macro F1 for each pipeline stage within head/torso/tail bands following \citet{edin_2023_coding}: head (top $50$ codes by training frequency, all with $>$$1{,}000$ occurrences), torso (rank $51$--$1{,}000$, $n{=}950$), and tail (rank $>$$1{,}000$, $n{=}2{,}681$). We merge Edin et al.'s \emph{few} ($11$--$50$) and \emph{tail} ($1$--$10$) bins into a single rank-based tail to keep three rows per panel; main-text \S\ref{sec:results:where:freq} quotes Edin's original $1$--$10$ tail F1 for direct comparability with prior work. The pipeline incurs a roughly uniform $\sim$$0.05$ micro-F1 cost across all three bands, while macro-F1 gains concentrate in the tail ($+0.048$) with a small torso lift ($+0.007$) and a modest head loss ($-0.023$). Band verification alone supplies most of the macro movement (head $-0.014$, torso $+0.025$, tail $+0.048$); subsequent gap-fill is approximately macro-neutral within each band.

\begin{table}[t]
\floatconts{tab:freq-band}{\caption{MIMIC-III \textsc{Full} code-level F1 by training-frequency band, following \citet{edin_2023_coding}, at the principled band (Appendix~\ref{app:setup}). Pipeline micro cost is roughly uniform across bins; macro gain is tail-concentrated. Macro-F1 values are over the in-distribution SFT vocabulary ($|C|{=}3{,}681$), all of whose codes have at least one test positive, so the scorable and full-label denominators coincide here.}}{%
\small
\setlength{\tabcolsep}{6pt}
\begin{tabular}{lcc}
\toprule
Stage & micro-F1 & macro-F1 \\
\midrule
\multicolumn{3}{l}{\emph{Head ($n{=}50$ codes)}} \\
\textsc{sft\_high}            & $0.722$  & $0.678$  \\
\quad +band\_verify           & $0.693$  & $0.664$  \\
\quad +full pipeline          & $0.680$  & $0.655$  \\
\quad $\Delta_\text{tot}$     & $-0.042$ & $-0.023$ \\
\midrule
\multicolumn{3}{l}{\emph{Torso ($n{=}950$ codes)}} \\
\textsc{sft\_high}            & $0.576$  & $0.469$  \\
\quad +band\_verify           & $0.552$  & $0.494$  \\
\quad +full pipeline          & $0.525$  & $0.476$  \\
\quad $\Delta_\text{tot}$     & $-0.051$ & $+0.007$ \\
\midrule
\multicolumn{3}{l}{\emph{Tail ($n{=}2{,}681$ codes)}} \\
\textsc{sft\_high}            & $0.361$  & $0.226$  \\
\quad +band\_verify           & $0.382$  & $0.274$  \\
\quad +full pipeline          & $0.308$  & $0.274$  \\
\quad $\Delta_\text{tot}$     & $-0.053$ & $+0.048$ \\
\bottomrule
\end{tabular}}
\end{table}

\paragraph{Per-chapter OOD recovery.}
Tables~\ref{tab:ood-chapter-diag} and \ref{tab:ood-chapter-proc} report the chapter-level pipeline-vs-\textsc{sft\_high} F1 delta on the OOD subset (codes outside the SFT classifier's training vocabulary); CIs as in Table~\ref{tab:pr-decomp-prf}. On diagnoses, recovery concentrates in chapters with stable, well-vocabularised terminology: \emph{Congenital Anomalies}, \emph{Injury and Poisoning}, and \emph{Infectious / Parasitic Diseases} are the top three. On procedures, the support gate ($\geq$$30$ events) leaves only five eligible chapters; \emph{Op.\ Musculoskeletal} leads. Chapters with high terminological variability (e.g.\ \emph{Mental Disorders}, \emph{Suppl.\ Factors Influencing Health}) sit at the bottom of the diagnosis ranking, consistent with the search-miss diagnosis in Appendix~\ref{app:ablations}.

\begin{table}[!htbp]
\floatconts{tab:ood-chapter-diag}{\caption{OOD per-chapter pipeline-vs-\textsc{sft\_high} $\Delta$F1 on MIMIC-III, all $18$ eligible diagnosis chapters (sorted by $\Delta$F1) at the principled band (Appendix~\ref{app:setup}). Per-chapter $\Delta$F1 is the binary chapter-presence F1 delta, so it is invariant to the macro denominator of \S\ref{sec:metrics}.}}{%
\small
\setlength{\tabcolsep}{4pt}
\resizebox{\columnwidth}{!}{%
\begin{tabular}{lrr}
\toprule
Chapter & $\Delta\text{F1}$ & $95\%$ CI \\
\midrule
Congenital Anomalies            & $+0.434$ & $[+0.338, +0.530]$ \\
Infectious / Parasitic          & $+0.355$ & $[+0.259, +0.452]$ \\
Injury and Poisoning            & $+0.313$ & $[+0.270, +0.356]$ \\
Neoplasms                       & $+0.209$ & $[+0.155, +0.263]$ \\
Respiratory System              & $+0.208$ & $[+0.133, +0.282]$ \\
Perinatal Period                & $+0.191$ & $[+0.100, +0.281]$ \\
Nervous System / Sense Organs   & $+0.177$ & $[+0.126, +0.228]$ \\
Skin / Subcutaneous Tissue      & $+0.174$ & $[+0.069, +0.279]$ \\
Blood / Blood-Forming           & $+0.164$ & $[+0.053, +0.275]$ \\
Endocrine / Metab.\ / Immune    & $+0.163$ & $[+0.082, +0.244]$ \\
Genitourinary System            & $+0.146$ & $[+0.082, +0.210]$ \\
Digestive System                & $+0.111$ & $[+0.061, +0.162]$ \\
Mental Disorders                & $+0.098$ & $[+0.046, +0.149]$ \\
Musculoskel.\ / Conn.\ Tissue   & $+0.094$ & $[+0.057, +0.132]$ \\
Suppl.\ Ext.\ Causes            & $+0.086$ & $[+0.026, +0.147]$ \\
Circulatory System              & $+0.067$ & $[+0.040, +0.095]$ \\
Symptoms / Ill-Defined          & $+0.049$ & $[+0.010, +0.087]$ \\
Suppl.\ Factors Infl.\ Health   & $+0.014$ & $[-0.004, +0.031]$ \\
\bottomrule
\end{tabular}}}
\end{table}

\begin{table}[!htbp]
\floatconts{tab:ood-chapter-proc}{\caption{OOD per-chapter pipeline-vs-\textsc{sft\_high} $\Delta$F1 on MIMIC-III, all $5$ eligible procedure chapters at the principled band; the $30$-event support gate excludes the remaining $9$.}}{%
\small
\setlength{\tabcolsep}{4pt}
\resizebox{\columnwidth}{!}{%
\begin{tabular}{lrr}
\toprule
Chapter & $\Delta\text{F1}$ & $95\%$ CI \\
\midrule
Op.\ Musculoskeletal           & $+0.265$ & $[+0.188, +0.342]$ \\
Op.\ Respiratory               & $+0.264$ & $[+0.142, +0.386]$ \\
Op.\ Digestive                 & $+0.193$ & $[+0.127, +0.260]$ \\
Op.\ Cardiovascular            & $+0.063$ & $[+0.017, +0.109]$ \\
Misc.\ Diag.\ / Therapeutic    & $+0.044$ & $[+0.026, +0.062]$ \\
\bottomrule
\end{tabular}}}
\end{table}

\section{Comparability of Recently Reported Systems}
\label{app:comparability}

Recent LLM-based and hybrid coding systems report headline numbers that are sometimes compared to ours. None of them is evaluated on the cleaned admission-level splits of \citet{edin_2023_coding} with the corrected macro-F1 formulation over the full label space, which is the protocol used throughout this paper. CLH \citep{motzfeldt-etal-2025-code} is evaluated on the evidence-span-annotated MDACE ICD-10 subset, with the label space constrained to the ${\approx}1$K MDACE codes against our $8{,}929$ and $26{,}193$, and under a different macro denominator. MAC \citep{li_2025_multi_agent} is compared against prompting baselines on MIMIC-III, without alignment to the Edin split or label space. MedCodER \citep{baksi-etal-2025-medcoder} is evaluated on a proprietary annotated corpus rather than MIMIC. \citet{zhang_2026_code_centric} report a relative macro-F1 gain over their own SFT baseline, under a different backbone and supervision signal. \citet{song_2021_generalization} evaluate zero-shot codes defined by training frequency within a fixed codebook, under a dedicated adversarial feature-generation setup rather than a deployed pipeline's OOD set; their $0.209$ zero-shot micro-F1 is quoted as context in \S\ref{sec:results:errors}. Reported numbers were re-verified against each published paper.

\section{Extended Limitations}
\label{app:limitations}

This appendix carries the full limitation statements summarised in the main text.

\paragraph{Empirical scope.}
Our evaluation rests on MIMIC-derived datasets from a single US academic medical centre; transfer to other clinical corpora with different hospital systems, non-US jurisdictions, or note types other than discharge summaries remains to be validated, and a third corpus with a distinct gold-construction protocol (e.g., an ICD-10-AM- or ICD-10-GM-coded source) is missing. The MDACE dataset is small ($89$ admissions not included in the MIMIC-III-CLEAN training set, single-annotator gold spans). Per-code test support is single-digit for many of the MIMIC-III-CLEAN OOD tail codes that enter the macro-F1 denominator (\S\ref{sec:metrics}). Compute and time constraints precluded multi-seed runs of the full Stage-1+Stage-2 pipeline, so seed-to-seed variance of the Stage-2 LLM components is not characterised; evaluation throughout treats MIMIC gold codes as ground truth despite known annotation noise, and we did not commission a clinical-coder review of pipeline outputs (in particular gap-fill recoveries) against an independent human gold standard. The paired before/after edition swap is not run (see \emph{OOD set and edition change} below).

\paragraph{Verifier trade-off frontier.}
The oracle headroom on band verification (Table~\ref{tab:oracle}) is an upper bound that appears on both datasets, but the within-band false-accept characterisation rests on a single $3$-variant MIMIC-III replication (Table~\ref{tab:variants-mimic-iii}) alongside a $10$-variant MDACE sweep (Appendix~\ref{app:variants}); a third corpus with a different gold-construction protocol, multi-seed Stage-2 reruns, and a clinical-coder review of band-verified outputs are missing (see \S\ref{sec:discussion:verifier}). No verifier stronger than GPT-OSS-120B was tested. Where false positives are read as codes documented in the note but missing from the billing labels, that reading is a hypothesis, since no coder reviewed them. The direct test of the corpus hypothesis is to score the same verifier decisions against both the MDACE and the MIMIC-III label sets on the admissions the two corpora share; this re-scoring is future work.

\paragraph{OOD set and edition change.}
The OOD set contains rare codes from the same ICD edition as the classifier's label set, namely gold codes outside that label set (\S\ref{sec:datasets}; for MIMIC-III-CLEAN, codes with fewer than ten occurrences across the three splits), not codes added in a later edition. We do not run the paired before/after edition swap (e.g., ICD-10-CM 2019 $\to$ 2023) that would test reachability of new-edition codes directly; that swap is future work. Absolute F1 on the OOD subset is small: on MIMIC-III the hybrid scores $0.085$ micro / $0.041$ macro under the full-label denominator, equivalently $0.085$ micro / $0.112$ macro under the scorable denominator of Table~\ref{tab:main} (the micro number is invariant to the macro denominator; cf.\ \S\ref{sec:metrics}). The result establishes that codes outside the classifier's label set are reachable through retrieval, not that performance on edition-introduced codes will be deployment-grade.

\paragraph{Stage-2 design dependencies.}
Several Stage-2 design choices encode assumptions we do not fully characterise. Evidence quotes are checked against the note but the check is not enforced. The gap analyst's quotes are matched after whitespace normalisation and flagged; items whose quotes all fail are retained, which applies to $11.6\%$ of the $65{,}517$ items extracted on the MIMIC-III test run. Verifier quotes are tested by exact substring match; a quote that fails is replaced by the placeholder \texttt{unavailable} and the decision is kept. On that run $40.2\%$ of accepted band verdicts ($20{,}547$ of $51{,}086$) and $68.6\%$ of accepted candidate verdicts ($32{,}255$ of $46{,}986$) carry the placeholder instead of a quote, whether emitted by the model or substituted by the check. The exact test is sensitive to line breaks, so part of this share is quotes that differ from the note only in whitespace. A passing check still admits matches on common phrases (\emph{history of}, \emph{chronic}) and does not verify that the matched span semantically supports the proposed code. The mutual-exclusivity constraint at candidate verification (at most one confirmed code per extracted term) is appropriate for competing near-synonyms returned by retrieval but can over-prune legitimate etiology/manifestation pairs or combination codes sharing a surface term; mutex over-suppresses genitourinary co-occurrence (Appendix~\ref{app:ablations}, Table~\ref{tab:mutex-ablation}). Guideline injection covers only US-issued manuals (ICD-9-CM, ICD-10-CM, ICD-10-PCS Official Guidelines for Coding and Reporting); non-US variants (e.g., the national coding standards for ICD-10-AM, ICD-10-CA, and ICD-10-GM) are not represented, and within-codebook advisory updates (e.g., American Hospital Association (AHA) \emph{Coding Clinic}) are not ingested. Threshold values are read from a single SFT validation curve; per-class threshold variation across the full vocabulary is not characterised (cf.\ batch-composition dependence noted by \citet{lipton2014thresholding}). The per-class pilot of Appendix~\ref{app:ablations} (Table~\ref{tab:per-class-thresholds}) confirms head-code macro-F1 has measurable room ($+0.047$ on top-$50$ at no overall cost), and per-code tuning is left to future work alongside per-code verification.

\section{Ethical Considerations}
\label{app:ethics}

\paragraph{Potential downstream harms.}
ICD coding sits directly in the reimbursement pipeline. Erroneous codes, whether under-coded (revenue loss) or over-coded (potential billing fraud), carry material consequences for patients, providers, and payers. Aggregated ICD-coded claims also feed public health surveillance and population-level epidemiological research (disease incidence estimation, health-system resource planning, cohort identification for secondary research); systematic mis-coding patterns introduced by an automated tool would propagate into those downstream analyses and bias them in ways that are hard to detect without ground-truth re-audit. Our pipeline is positioned as a \emph{diagnostic study} of where hybrid SFT--LLM coding succeeds and fails (\S\ref{sec:discussion}); we explicitly argue against treating its OOD performance as deployment-grade (\S\ref{sec:conclusion}, Limitations). Any deployment in a live billing or surveillance workflow would require, at minimum: (i)~clinical-coder review of every machine-suggested code prior to submission, (ii)~prospective evaluation on the deploying institution's own note distribution and coding protocol, and (iii)~ongoing audit against the post-hoc gold standard. We do not endorse use as an autonomous billing system.

\paragraph{LLM-specific risks in the clinical setting.}
The Stage-2 LLM components (band verifier, gap analyst, candidate verifier) can hallucinate. Evidence quotes are checked against the note but not enforced, and a large share of accepted codes carry no quote (Appendix~\ref{app:limitations}); a passing check cannot guarantee that the matched span semantically supports the proposed code. For any clinical deployment, the human-in-the-loop coder remains the load-bearing safeguard; the LLM components should not be trusted as autonomous decision-makers.

\paragraph{Compute footprint.}
A single full-pipeline run on MIMIC-III FULL test (8{,}713 admissions) at the GPT-OSS-20B operating point uses approximately $1.6$ wall-clock seconds per note (single H200, 96 in-flight requests), i.e.\ roughly $4$ GPU-hours per evaluation pass. The Stage-1 SFT training run uses $\approx 26$ H200 GPU-hours per dataset checkpoint. Total project compute, including ablations and prompt sweeps, sits in the low-thousands of H200 GPU-hours; we recognise this footprint is material.

\paragraph{Disclosure of AI assistance.}
A large language model assistant (Anthropic Claude) was used in this project for (i)~sentence-level copy editing and style checks during manuscript preparation; (ii)~code review and optimisation suggestions for the released codebase; and (iii)~iterative prompt refinement following the autoresearch protocol of~\citet{karpathy2026autoresearch}: nine accepted gap-analyst iterations selected on development-split macro-F1 (Appendix~\ref{app:ablations}), and the band-verifier prompt variants V1 to V9 of Appendix~\ref{app:variants}, which are reported in full. Item (iii) is methodologically significant, which is why we document it here, in Appendix~\ref{app:ablations}, and in Appendix~\ref{app:variants}. All experimental designs, dataset and metric choices, claims, and writing decisions are the authors' own; every generated suggestion, including each prompt iteration, was reviewed and accepted by a human author against pre-specified acceptance criteria, and final prompts were frozen before evaluation on held-out splits.

\end{document}